\documentclass[journal]{IEEEtran}

\usepackage{cite}
\usepackage[pdftex]{graphicx}
\graphicspath{{figures/}}
\DeclareGraphicsExtensions{.pdf,.jpg} %

\usepackage{array}
\usepackage{adjustbox} %
\usepackage[caption=false,font=footnotesize]{subfig}
\usepackage{stfloats} %
\usepackage{url}
\usepackage[english]{babel}
\usepackage{blindtext}
\usepackage{bm,amssymb,amsmath,color,algorithm,algorithmic,url}%
\usepackage{flushend}
\usepackage{array}
\usepackage{multirow}
\newcolumntype{C}[1]{>{\centering\arraybackslash}p{#1}}

\begin{document}
\title{ViTacDex: Visuo-Tactile Policy Learning for Dexterous In-hand Object Reorientation}
\author{
Max Yang\textsuperscript{\textcolor{blue}{*}},
Wenhao He\textsuperscript{\textcolor{blue}{*}},
Chenghua Lu,
Yijiong Lin,
David A.W. Barton\textsuperscript{\textcolor{blue}{\textdagger}},
Nathan F. Lepora\textsuperscript{\textcolor{blue}{\textdagger}}%
\thanks{\textsuperscript{*}Max Yang and Wenhao He contributed equally to this work.}
\thanks{\textsuperscript{\textdagger}David A.W. Barton and Nathan F. Lepora contributed equally.}
\thanks{The authors are with the School
of Engineering Mathematics, and Bristol Robotics Laboratory, University of Bristol, Bristol, UK.}%
}

\markboth{}{}

\maketitle

\begin{abstract}
In-hand object reorientation is a fundamental yet challenging capability for dexterous robot manipulation. Both vision and tactile sensing can provide complementary information necessary for robust control under uncertainty that generalizes across diverse objects and sensing conditions. In this work, we present \textit{ViTacDex}, a visuo-tactile policy learning framework for general in-hand object reorientation. Our approach formulates reorientation as a goal-conditioned axis–angle rotation task and adopts a two-stage teacher–student training paradigm to distill a policy for the real-world sensing modalities of vision, tactile sensing, and proprioception. We introduce a visuo-tactile representation that combines partial point cloud observations, partially observable object pose, and dense tactile features, together with domain randomization to model realistic sensing uncertainties such as occlusion and noise. We further integrate an occlusion-aware pose tracking pipeline and learned tactile perception models for real-world deployment. Simulation experiments demonstrate that the proposed visuo-tactile policy outperforms unimodal baselines and remains robust under severe visual degradation. Real-world experiments on a tactile-enabled Allegro hand demonstrate zero-shot transfer across diverse unseen objects and challenging conditions, highlighting the complementary roles of vision and touch to enable precise control under inherently unstable grasp configurations and severe partial observability. Overall, this shows a new level of human-like dexterity with robot hands and points towards more complex manipulations such as dexterous tool use.
\textcolor{blue}{Project website: \url{https://he-relier.github.io/ViTacDex/}.}
\end{abstract}

\IEEEpeerreviewmaketitle

\section{Introduction}

In-hand object reorientation is a fundamental skill of human and robot in-hand manipulation, as it enables an object’s pose to be adjusted within a grasp while the object is being held securely~\cite{bicchi2002hands}. This capability underpins a wide range of dexterous behaviors, including tool use and other forms of fine-grained manipulation required for assembly and everyday manual interaction~\cite{bullock2013hand}. %
Moreover, in-hand reorientation represents a particularly challenging instance of contact-rich manipulation, requiring coordinated finger motion, precise force control, and robust perception under partial observability. As such, it serves as a widely used benchmark for evaluating a robot’s dexterity, control, and perception capabilities~\cite{andrychowicz2020learning, chen2023visual}. A general in-hand reorientation policy should handle diverse object geometries, surface appearances, and surface textures, for any target object pose in any hand direction, even when the hand is in motion. Such tasks should be achievable with the robotic counterparts of the human senses of vision, proprioception, and touch.

For robot manipulation, vision can provide external, exteroceptive observations of the environment and object geometry, enabling estimation of global object states that indicate task completion. However, sim-to-real transfer is challenging, since visual observations are degraded in practice ({\em e.g.} by unknown background clutter, changing environmental conditions, occlusion and limited field of view). The diversity and unpredictability of these conditions limit training environments that capture visual disturbances typical of real-world deployment~\cite{pmlr-v270-yuan25b}. Specifically, a robot’s fingers can frequently occlude the object and contact regions, obscuring visual information needed for stable control~\cite{handa2023dextreme,singh2024dextrahrgb}. One approach to general in-hand orientation is to use depth-based visual observations that represent both the current state and the target configuration as point clouds~\cite{chen2023visual}. However, this cannot distinguish geometrically equivalent orientations: a geometric target point cloud alone cannot unambiguously specify a desired rotation about an object’s symmetry axis. Their experiments demonstrate reorientation with upward- and downward-facing hands trained specifically for those hand configurations, whereas robustness across arbitrary hand orientations and prolonged visual occlusion remains an important challenge. %

In contrast to vision, tactile sensing is an interoceptive sensing modality that directly measures physical interactions between the robot and the object. It is complementary to vision: tactile sensing provides local contact information that is insensitive to external visual disturbances, while vision provides global information about the object and its pose needed to assess progress toward the goal. As such, it enables robots to reason explicitly about contact, improving reliability and robustness when handling challenging objects, which is particularly important for high-precision control in contact-rich manipulation tasks~\cite{qi2023general,ye2026visual}. However, using vision with tactile sensing for robust, generalizable goal-driven in-hand reorientation remains challenging: a multimodal manipulation policy must leverage both vision and tactile sensing under varying levels of noise without overfitting to idealized, noise-free conditions or underfitting when visual observations are corrupted. Learning to balance across diverse objects and sensing conditions remains a central challenge for general in-hand reorientation and corresponding manipulation tasks.

\begin{figure}[t]
\centering
\includegraphics[width=0.48\textwidth, trim={0 0 0 50}, clip]{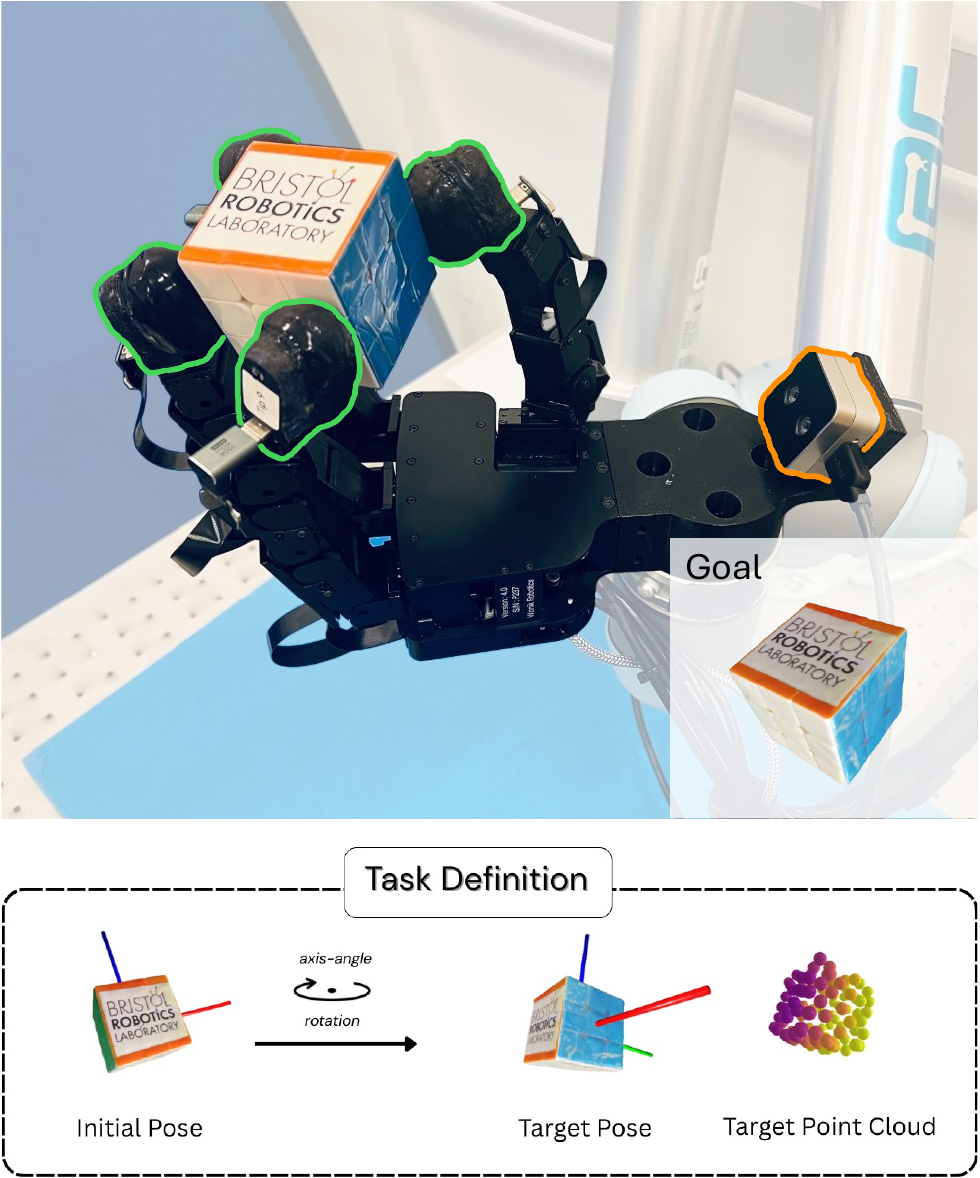}
\caption{\textit{Top:} Experiment setup: we use a multi-fingered Allegro hand with custom tactile sensors attached to the fingertips and a wrist-mounted RealSense D405 to perform in-hand reorientation. The hand is attached to a UR5 robot arm to provide different hand orientations. \textit{Bottom:} The axis-angle in-hand reorientation problem. Given an initial pose and an axis-angle rotation command relative to the hand frame of reference, the robot rotates an object using fingertip precision grasps to a target object orientation. }
\label{fig:initial_task}
\end{figure}

In this paper, we introduce ViTacDex, a sim-to-real policy-learning framework for general in-hand object reorientation using vision and touch. Our goal is to enable robust reorientation of diverse objects, including challenging high-aspect-ratio shapes, using fingertip precision grasps. To do this, we formulate the task as a desired axis–angle rotation relative to the object’s initial orientation~(Fig.~\ref{fig:initial_task}), allowing the rotation command to be specified without knowledge of the object’s absolute pose and when visual pose estimates are unavailable. For policy training, we treat this as a goal-conditioned learning problem and introduce privileged contact observations to train a general in-hand reorientation policy for arbitrary target axis–angle rotations across different hand configurations. For deployment, this policy is distilled into a student model using only sensory information available during real-world deployment: vision, tactile sensing, and proprioception. %

To support visuo-tactile sim-to-real transfer, we randomize point-cloud observations and pose feedback during student training. Point-cloud randomization combines sensor perturbations with rendered distractors to model clutter and occlusion. Pose randomization introduces estimation noise, delay, and intermittent availability to approximate disruptions caused by different types of occlusion. For real-world deployment, we use a wrist-mounted RGB-D camera to generate point-cloud observations and an occlusion-aware tracking module to estimate object pose given the object geometry. We also train a tactile perception model to predict contact pose and force from tactile images. Together, these components enable zero-shot sim-to-real transfer across diverse object shapes and arbitrary hand orientations, with robustness to substantial visual disturbances encountered during deployment.

In summary, our principal contributions are: \\
1) \textbf{General goal-conditioned reorientation:} We develop a policy-learning framework to execute desired axis–angle rotations across diverse object geometries and hand orientations using fingertip precision grasps. Privileged shape and contact observations support learning without external support to the object such as a palm. \\
2) \textbf{Visuo-tactile learning under partial observability:} We develop a student observation representation and training scheme that combine randomized point-cloud with intermittently available pose observations, alongside tactile features and proprioception. Through simulation experiments, we isolate the contributions of each sensing modality across operating conditions and noise levels, demonstrating how sensing and observability affect the robustness of the goal-driven controller as visual information becomes degraded or unavailable.
 \\
3) \textbf{Zero-shot real-world deployment:} We integrate the learned policy with occlusion-aware visual pose tracking and tactile pose predictions, to demonstrate zero-shot visuo-tactile transfer to unseen real-world objects across varying hand orientations, including deployment under challenging conditions of background clutter, occlusion, and unreliable pose tracking.
 \\
4) \textbf{Extensive evaluation in simulation and reality:} To support policy learning and evaluate generalization and robustness, we curate over 200 simulated objects and 14 real-world objects spanning a broad range of geometries, material properties, and physical characteristics.

We validate our approach on a fully actuated, four-fingered Allegro hand~\cite{wonikAllegroHand} equipped with vision-based TacTip tactile sensors~\cite{ward2018tactip,lepora2022digitac} (Figure~\ref{fig:initial_task}). We build on our AnyRotate system, which demonstrated state-of-the-art continuous gravity-invariant in-hand object rotation about arbitrary axes~\cite{pmlr-v270-yang25c}. By extending to gravity-invariant goal-driven reorientation to a target object pose, our experiments demonstrate that vision and touch together enable robust manipulation across diverse objects and under degraded or intermittent visual feedback.

\section{Related Work}\label{sec:origins}

\subsection{Dexterous Manipulation}
Robotic in-hand manipulation comprises coordinated object motions within a grasp~\cite{bicchi1995dexterous,okamura2000overview,bicchi2002hands}, including rotation~\cite{qi2023hand,bhatt2021surprisingly}, translation~\cite{yin2025learning,yin2025dexteritygen}, pivoting~\cite{toskov2023hand,vina2015gravity}, and finger gaiting~\cite{khandate2022feasibility,xue2023dynamic,khandate2023sampling}. Goal-directed object reorientation is a particularly general in-hand manipulation skill because it subsumes many other manipulation primitives, and is defined naturally from an object-centric perspective invariant to specific grasp configurations and finger motions. Prior systems demonstrate reorientation with palm support~\cite{handa2023dextreme,chen2025fbi}, or in palm-up and palm-down configurations~\cite{chen2023visual,qi2025simple}. Reorientation using fingertip precision grasps without palm or external support enables manipulation across varying hand orientations, but requires precise coordination to support the object against gravity while changing finger contacts. Our work builds on the above to integrate visuotactile learning for a robust, general reorientation policy across hand orientations.

Object geometry further constrains which grasps and contact transitions are feasible. Slender and flat objects offer restricted contact regions, making stable reorientation particularly challenging. Prior work has explored shape-conditioned reorientation~\cite{pitz2024shape}, pen spinning~\cite{wang2024lessons}, and grasp selection for unwieldy objects~\cite{roestel2025composing}. Although these approaches demonstrate manipulation across varied geometries, generalizing contact strategies across a broad range of object shapes and aspect ratios remains challenging. We study goal-conditioned reorientation across diverse shapes and sizes including irregular, flat, and elongated geometries. Our work combines privileged shape and contact information during training with a deployable policy that integrates vision, tactile sensing, and proprioception.

\subsection{Dexterous Control}
Traditional approaches for in-hand object manipulation have relied on accurate models of the interaction physics and motion planning to achieve precise control of the object~\cite{platt2004manipulation, saut2007dexterous, bai2014dexterous, sundaralingam2018geometric, gao2023real, pang2023global, morgan2022complex}. By formulating the problem from an object-centric perspective, these methods explicitly modelled the contact kinematics, frictional constraints, and grasp stability, to compute control actions by planning feasible object motions within the hand. They have shown impressive dexterous skills manipulating complex object shapes~\cite{li2014learning}, under unknown disturbances and object dynamics~\cite {khadivar2023adaptive}, and in collision-free manner ~\cite{gao2024enhancing}. While such approaches offer strong interpretability and theoretical guarantees under idealized assumptions, their performance is highly sensitive to modeling errors, unobserved contact changes, and uncertainties in friction and compliance, which limit their robustness for real-world, contact-rich manipulation.

Learning-based control has emerged as a promising approach to generalizable dexterity, supported by increasing access to training data~\cite{andrychowicz2020learning, akkaya2019solving, nagabandi2020deep, pmlr-v229-huang23d}. In particular, low-cost teleoperation systems have made learning directly from real-world demonstrations increasingly accessible~\cite{Qin-RSS-23, Wang-RSS-24, pmlr-v270-shaw25a, arunachalam2022holo, iyer2024open, tao2025dexwild}. However, due to the limitations of current teleoperation systems for agile and dynamic contact-rich tasks, sim-to-real methods have remained a major source of advancements for in-hand dexterous manipulation~\cite{chen2022system, qi2023hand, qi2023general, allshire2022transferring, handa2023dextreme, wang2024lessons}. Real-world performance nevertheless depends on discrepancies between simulation and reality in object properties, robot dynamics, actuation, and sensory feedback. These interacting sources of uncertainty, together with the difficulty of modeling and controlling changing contacts, complicate generalization across objects and manipulation goals, which has resulted in many prior work simplifying the problem to manipulating a smaller set of objects or learning a subset of skills (such as rotation only around the $x$-, $y$- or $z$-axes)~\cite{sievers2022learning, rostel2023estimator, pitz2023dextrous}. Our work addresses these challenges through a goal-conditioned reorientation formulation and a visuo-tactile policy designed to manipulate diverse objects toward arbitrary target orientations.

\begin{figure*}[t]
    \centering
    \includegraphics[width=1\linewidth]{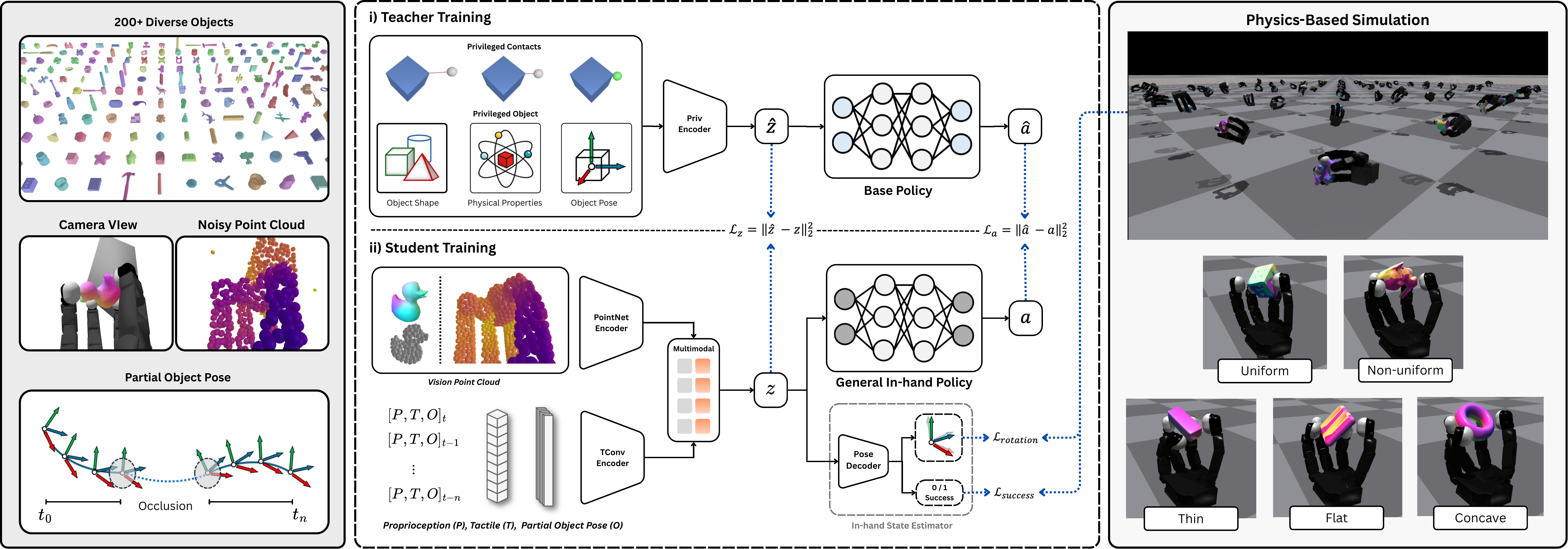}
    \caption{Overview of the approach: \textit{Left}: The simulation setup including the curated training object set, noisy point cloud and partial object pose formulation. \textit{Middle}: Training using teacher-student policy distillation. The teacher is trained using privileged shape and contact information with RL, and the student aims to imitate the teacher's action given real-world observations. \textit{Right}: Training environment for performing in-hand reorientation in any hand direction, with a few example objects from the diverse object set used.}
    \label{fig:workflow}
    \vspace{-0em}
\end{figure*}

\subsection{Tactile Sensing}
Stable dexterous manipulation requires feedback about where contacts occur and how they are loaded. Compact, affordable vision-based tactile sensors provide rich local measurements by capturing fine spatial variations in contact geometry and surface deformation through high-resolution tactile images~\cite{li2025classification,ward2018tactip,lepora2022digitac}. However, training policies to use this information in simulation requires bridging differences in contact dynamics, sensor deformation, image appearance, and calibration. To support such training, tactile-image generation methods ~\cite{gomes2021generation} and simulators such as TACTO~\cite{wang2022tacto}, Taxim~\cite{wang2022tacto}, and Tacchi~\cite{chen2023tacchi} approximate the geometry, optical response, and contact deformation. Because these approximations leave discrepancies between simulated and real observations, complementary adaptation methods address the image-domain gap through image-to-image translation~\cite{church_tactile_2021, jianu2021reducing, chen2022bidirectional}.

For dexterous control, tactile representations range from contact indicators to continuous contact features and inferred object state~\cite{yin2023rotating,khandate2023sampling}. An alternative transfer strategy learns an observation model that maps real tactile images into explicit features available in simulation~\cite{yang2023sim, pmlr-v270-yang25c}. This representation carries spatial and loading information beyond contact presence while allowing policy training without tactile-image rendering. We adopt this contact-feature representation and investigate its role alongside proprioception and visual feedback for goal-conditioned reorientation. Our focus is how local interaction feedback supports stable manipulation as visual measurements become degraded or intermittently unavailable.

\subsection{Visuotactile Sim-to-Real}
Vision is a widely established sensing modality for dexterous manipulation, providing rich spatial information about the scene. From a single depth camera, visual observations can be used to infer object geometry, estimate object pose, track robot state, and reason about the spatial relationship between the hand and the object~\cite{chen2023visual,handa2023dextreme,singh2024dextrahrgb}. However, vision alone becomes unreliable during manipulation due to frequent self-occlusions, limited visibility of contact regions, and sensitivity to lighting and calibration errors, making it insufficient for accurately resolving the contact states and fine-grained interaction dynamics required for robust dexterous control. Tactile sensing offers a robust complement to vision for dexterous manipulation~\cite{yin2023rotating, pmlr-v270-yang25c}.Prior sim-to-real visuo-tactile approaches have demonstrated continuous in-hand rotation by fusing depth observations with tactile contact features~\cite{qi2023general}, or by integrating vision with a point-cloud-based tactile representation~\cite{yuan2024robot}. However, goal-driven reorientation introduces the additional challenge of assessing progress toward a specified orientation when visual feedback becomes unreliable or unavailable. We address this challenge by combining rich tactile contact features with noisy point clouds and partial object pose estimates to learn robust, goal-driven reorientation policies.

\section{Method}
\begin{figure*}[t!]
    \centering
    \includegraphics[width=1\linewidth]{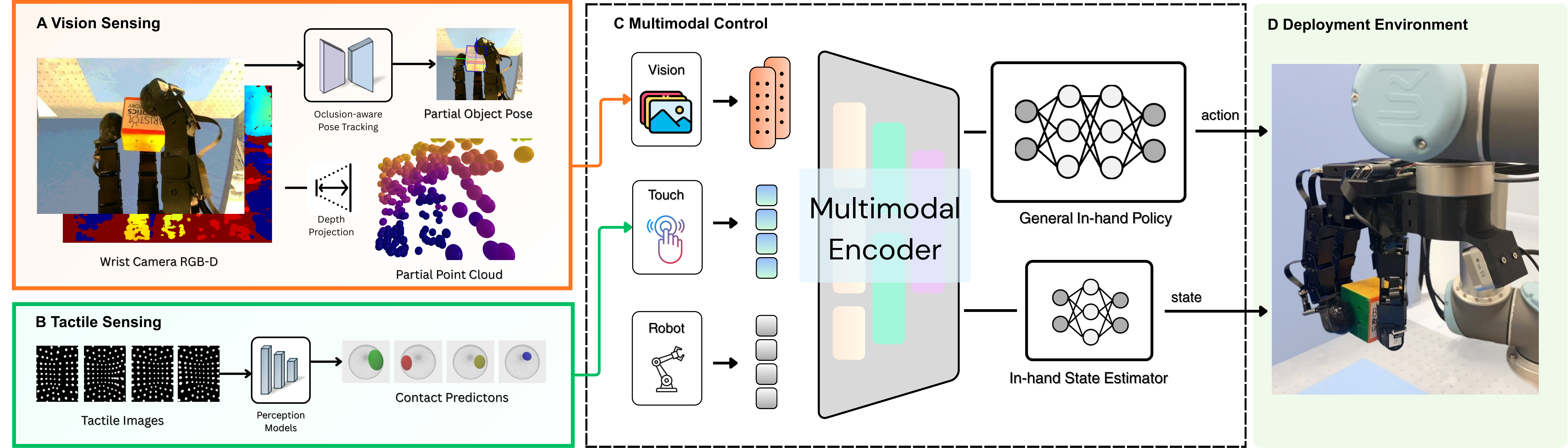}
    \vspace{-1.5em}
    \caption{Real-world deployment pipeline: A vision perception module processes RGB-D images to estimate partial object pose and point cloud observations, while a tactile perception module extracts contact features from processed tactile images. These visual and tactile observations, together with robot proprioception, are fused by the policy to generate control actions on the real robot.}
    \label{fig:tactile_sim_real}
\end{figure*}

We develop a sim-to-real learning framework for goal-conditioned in-hand object reorientation using fingertip precision grasps without palm or external support. Our approach comprises two learning stages followed by real-world deployment. First, we train a teacher policy through reinforcement learning using privileged object-state, shape, and contact information available in simulation. We then distill the teacher into a student policy that uses proprioception, tactile contact features, partial point clouds, and intermittently available object pose estimates. During student training, visual observation randomization introduces point-cloud clutter and occlusion together with noisy, delayed, and intermittently available pose feedback, exposing the policy to varying visual sensing conditions. For deployment, learned tactile perception models and an occlusion-aware pose-tracking module provide the observations required by the student policy. The following subsections describe the reorientation task and teacher learning, student distillation, and sim-to-real deployment. Figures~\ref{fig:workflow} and~\ref{fig:tactile_sim_real} summarize the training and deployment pipelines.

\subsection{General In-hand Object Reorientation}
\label{sec:teacher_learning}

Given an initial object pose, we define in-hand reorientation as rotating the object about a specified axis by a desired angle (see Figure~\ref{fig:initial_task}). The resulting target orientation is ~$R_{\text{target}} = R_{\text{rel}} \, R_0$, where $R_0$ is the initial orientation, $R_{\text{rel}}$ is the relative rotation command, and $R_{\text{target}}$ the desired target orientation. When the initial orientation is known, the required relative rotation can be computed from the target orientation. Otherwise, the task can be specified directly via an axis–angle relative rotation command. An episode is considered successful if the object achieves the desired rotation within a specified tolerance and maintains a stable grasp for a predefined duration.

\textbf{Base Observations:} The Allegro hand has 4 fingers and 16 joints. The base observation $O_t$ contains the current and target joint position $q_t, \bar{q}_t \in \mathbb{R}^{16}$, previous action $a_{t-1} \in \mathbb{R}^{16}$, fingertip position $f^p_t \in \mathbb{R}^{12}$, fingertip orientation $f^r_t \in \mathbb{R}^{16} $. We also include fingertip contact readings, binary contact $c^{\rm{binary}}_t \in \{0, 1\}^4$, contact pose $c^{\rm{pose}}_t \in \mathbb{S}^8$, contact force magnitude $c^{\rm{force}}_t \in \mathbb{R}^4$. These observations are available in the real world from either the robot or mounted tactile sensors and can be directly used for the policy network.

\textbf{Privileged Observations:} During teacher training, we use several types of privileged shape and contact information to improve the stability and robustness of the learned manipulation policy. For shape representation, points are sampled from the object mesh, transformed using the object pose, and then encoded into a low-dimensional feature vector $z_t^{\rm shape}$. To enhance spatial awareness, we additionally encode the geometric relationship between the fingertips and object surface with the distance field $d_c =\min_{p \in \mathcal{S}_o} \left\|p - p_f\right\|_2$, where $\mathcal{S}_o$ denotes the object surface and $p_f$ the fingertip position. This distance field is also used to filter contact readings to provide privileged contacts between the robot and the object. The privileged information also includes object position, object orientation, delta (change in) object rotation, and the current goal orientation. Full details are in Appendix~\ref{sec:appendix_observations}. The privileged observation is encoded using a multi-layer perceptron and concatenated with base observations as input to the policy network. We found that this set of observations provides effective contact shape representations needed for precise and stable control of challenging object shapes.

\textbf{Action Space:} At each time step, the action output from the policy is $a_t:=\Delta \theta \in \mathbb{R}^{16}$, the relative joint positions of the robot hand. To encourage smooth finger motion, we apply an exponential moving average filter to compute the target joint positions, defined as $\bar{q}_t = \bar{q}_{t-1} + \Tilde{a}_t$, where the smoothed action output is $\Tilde{a}_t = \eta a_t + (1-\eta)a_{t-1}$. We control the hand at 20\,Hz and limit the action to $\Delta \theta \in [-0.035, 0.035]^{16}$ rad.

\textbf{Reward Design:} In the following, we explain the goal-based reward used for learning multi-axis object rotation:
\begin{equation}\label{eq:push_reward}
        r = r_{\rm goal} + r_{\rm contact} + r_{\rm stable} + r_{\rm terminate}.\\
\end{equation}

The object reorientation objective is defined by $r_{\rm goal}$: we use a keypoint formulation $\mathcal{K}(||k^{\rm o}_i - k^{\rm g}_i||)$ to define target poses~\cite{allshire2022transferring} and apply a keypoint distance threshold $d_{\rm tol}$ to decide if a goal has been reached. provide. We use $r_{\rm contact}$ to maximize contact sensing that rewards tip contacts and penalizes contacts with any other parts of the hand. Several other terms are included to encourage stable reorientation in $r_{\rm stable}$: an object angular velocity penalty, a hand-pose penalty, a controller work-done penalty, and a controller torque penalty. Finally, we include an early termination penalty $r_{\rm terminate}$ if the object falls out of the grasp or deviates too far from the target pose. Full technical details of the reward function are given in Appendix~\ref{sec:reward}.

\textbf{Grasp Generation and Refinement:} To perform the reorientation task, each episode is initialized with the object in a precision grasp. These initial grasps must be sufficiently stable to withstand disturbances while avoiding configurations that limit manipulability. They should also cover a diverse range of grasp poses to ensure broad state-space coverage and facilitate effective exploration during training. Consequently, generating stable and diverse initial grasps is critical for successful policy learning, as poor initializations can limit the discovery of effective manipulation strategies.

We collect stable grasps by executing rollouts in a static grasping environment, where the hand maintains a fixed pose and grasp stability is evaluated. A set of grasp poses can be defined by the joint positions $q$ and object pose $p_o$. For each object, we initiate its position at a fixed distance above the base of the hand with a random pose, while setting the hand joints to a canonical palm-up grasp configuration. We then apply a randomly-sampled perturbation to the joint positions $\mathcal{U}(-0.3, 0.3)$\,rad. We simulate the environment by 120 steps (6 seconds) during which the gravity direction is sequentially varied along the six principal axes of the hand ($\pm x$-, $\pm y$, $\pm z$-axes). A grasp is recorded (up to 400 per object) if the following conditions are satisfied:
\begin{itemize}
  \setlength{\itemsep}{0pt}
  \setlength{\topsep}{0pt}
  \setlength{\parsep}{0pt}
  \item The number of tip contacts $>2$ and includes the thumb.
  \item The number of non-tip contacts is zero.
  \item The total fingertip-to-object distance $<0.15$\,m and individual fingertip-to-object distance $<0.06$\,m.
  \item The total fingertip-to-canonical distance $<0.2$\,m and individual fingertip-to-canonical distance $<0.08$\,m.
  \item The object remains stable for the duration of the episode.
\end{itemize}

As in-hand reorientation requires continuous regrasping across arbitrary hand orientations, the static grasping environment provides only an approximate distribution of feasible grasps. Consequently, some collected grasps may still fail during training. To address this, we introduce an online grasp refinement process in which failed grasps are replaced with grasp poses recorded at successful task completion. This iterative procedure progressively filters out unstable or poorly manipulable grasps, retaining those that support effective in-hand reorientation. As target object poses are fully randomized, the resulting grasp set is both stable and diverse, facilitating efficient policy learning.

\textbf{Domain Randomization and Adaptive Curriculum: }We apply domain randomization during teacher training to improve policy robustness and facilitate sim-to-real transfer. This includes randomization over observations, physical properties, actuation, and other environment parameters (see Table~\ref{table:domain_randomizaton} in Appendix~\ref{sec:domain_random} for full details). In addition, we employ both a gravity curriculum and a reward curriculum to improve learning efficiency~\cite{pmlr-v270-yang25c}.

\subsection{Teacher-Student Policy Distillation}
\label{sec:student_learning}
The policy trained as described in Section~\ref{sec:teacher_learning} relies on privileged information and is therefore not directly deployable in the real world. In particular, observations such as object pose, angular velocity, physical properties, and privileged contact information are not readily available during deployment. To address this, we adopt a policy distillation approach~\cite{qi2023hand, qi2023general}, transferring the teacher policy to a student policy that operates solely on real-world sensing modalities, namely proprioception, tactile sensing, and vision. A central hypothesis of this training pipeline is that the teacher’s privileged information, along with its latent representation $z$ and actions $a$, can be partially recovered from these sensing modalities. Therefore, the student representations, network architecture, and training formulation are carefully designed to reconstruct the teacher’s behavior while preserving the generality of the learned policy.

The objective of the student policy is to combine visual observations with rich tactile contact features and proprioception to perform goal-directed reorientation under imperfect visual feedback. Vision provides object geometry and pose information for assessing progress toward the target, while tactile sensing provides local contact pose and force information and proprioception describes the hand states. These complementary observations support continued manipulation when visual measurements are corrupted or pose updates are temporarily unavailable. The central aim is to retain visual guidance toward the goal while using contact and hand-state feedback, which are unaffected by visual clutter and occlusion, to maintain stable manipulation through interruptions in vision.

\textbf{Goal Representation:} In addition to specifying a relative rotation target, we provide a visual goal in the form of an object point cloud rendered at the target pose. This is motivated by the fact that, under inaccurate or unreliable pose estimates, the agent cannot depend solely on the target pose to complete the task. The visual goal therefore provides complementary guidance, enabling the agent to align the object with the desired orientation using visual feedback.

\textbf{Simulated Touch:} Stable fingertip manipulation requires feedback about where contacts occur and how they are loaded as the fingers reposition the object. Tactile sensing directly provides this local interaction information, helping the policy assess grasp stability under uncertain real-world conditions. We therefore use explicit tactile contact features alongside proprioception and vision, providing contact feedback that allows the policy to remain stable during visual occlusion.

For each fingertip, we use a binary contact indicator, two angular contact-pose features, and contact-force magnitude~\cite{pmlr-v270-yang25c}. The binary indicator distinguishes contact from separation, allowing the policy to observe changes in the contact configuration during finger gaiting. The angular features characterize the direction of contact relative to the sensor, providing spatial information beyond contact presence alone. Force magnitude describes contact loading, allowing the policy to distinguish weakly loaded contacts from stronger interactions. Together with the hand configuration, these features provide information relevant to maintaining support and coordinating contact changes during reorientation.

We construct tactile observations from rigid-body contact information. For each fingertip, the contact position \(\mathbf{C}=(C_x,C_y,C_z)\), expressed relative to the sensor’s reference origin in its local frame, defines a direction \(\hat{\mathbf{C}}=\mathbf{C}/\|\mathbf{C}\|\). We convert this direction into two angular coordinates representing the contact pose. The contact-force vector \(\mathbf{F}=(F_x,F_y,F_z)\) provides the force magnitude \(f=\|\mathbf{F}\|_2\), while thresholding determines contact presence. To approximate the real sensor and perception pipeline, we apply exponential smoothing to force readings, clip and rescale contact-pose and force features to compatible sensing ranges, and introduce observation noise to represent estimation errors. This shared representation reduces discrepancies between simulated observations and real sensor outputs without explicitly modeling elastic deformation~\cite{pmlr-v270-yang25c}.

\textbf{Simulated Vision:} The student receives partial point clouds and intermittent object pose estimates from a wrist-mounted RGB-D sensing pipeline. These observations share a visual source but respond differently to disturbances. Clutter can introduce irrelevant geometry into the point cloud, while occlusion removes visible object surfaces and can interrupt pose tracking. A single disturbance may therefore degrade both observations, although useful partial geometry can remain available after tracking is lost. To expose the student to these different observation conditions, we randomize point-cloud quality together with pose-observation accuracy, delay, and availability. Rendered distractors introduce scene-dependent clutter and occlusion, while pose perturbations and intermittent masking cover combinations of degraded geometric observations and interrupted pose feedback. The aim is to span a broad range of plausible deployment conditions so that the policy can use the remaining visual information together with tactile and proprioceptive feedback. Figure~\ref{fig:workflow} illustrates the sensing pipeline; the two components are described below, with parameters in Appendix~\ref{sec:domain_random}.

\textit{(i) Point-cloud observation randomization:} We obtain partial point clouds by projecting simulated depth images into 3D using the camera intrinsics and extrinsics. We use \emph{nvdiffrast}~\cite{Laine2020diffrast} to render 128$\times$128 depth images on the GPU and apply farthest point sampling to downsample the projected points. To model measurement and viewpoint variation, we perturb camera pose and corrupt the point observations. We additionally generate random convex distractor meshes around the hand--object interaction at the start of each episode and keep them fixed throughout the episode. Rendering these meshes with the scene introduces spatially structured clutter and occlusion, complementing point-level noise.

\textit{(ii) Pose observation noise and availability randomization:} We perturb the observed pose with static and time-varying noise, introduce temporal delay, and intermittently mask pose updates. A probability parameter sampled at the start of each episode controls pose availability, together with a duration parameter governing how long observations remain available. The policy receives a binary availability indicator $o^{\mathrm{ori}}_t$, the last observed pose $\tilde{q}^{o}$, and its age $\tau^{\mathrm{ori}}=t-t^{\mathrm{last}}$. This representation distinguishes a fresh observation from a retained observation during tracking loss. We express the partial object pose and goal using a relative pose formulation.

\textbf{Architecture: } We encode the goal point cloud and partial point cloud using two separate PointNet encoders~\cite{qi2017pointnet}, producing two latent features concatenated into a vision representation~$z^{\text{vision}}$. To ensure stable control under partial observability, we include a temporal history of proprioception, tactile feedback, and partial object pose, encoded using a temporal transformer to produce a history latent vector~$z^{\text{history}}$. The vision and history representations are fused using a multimodal transformer to produce the student latent vector~$\hat{z}$. The student policy adopts the same actor-critic architecture as the teacher policy $a_t = \pi_\theta(O_t, a_{t-1}, z_t)$, which takes in the base observations and returns a Gaussian distribution with diagonal covariances $a_t \equiv \mathcal{N}(\mu_\theta, \Sigma_\theta)$. In addition to action prediction, the student includes auxiliary decoders that estimate the relative object rotation since the last observed pose, as well as a binary success indicator for task completion. These auxiliary predictions provide internal signals that help the agent assess task progress when object pose information is unavailable.

\textbf{Training: }The student encoders are trained from scratch and the policy network is initialized with the weights from the teacher policy. We train both the student encoders and student policy network via supervised learning while keeping the teacher frozen. We minimize the mean squared error (MSE) of the latent vectors $z_t$ and $\bar{z_t}$, and negative log-likelihood loss (NLL) of the action distributions $a_t$ and $\bar{a_t}$. We also minimize the rotation loss $\mathcal{L^{\rm{rotation}}}$, and success loss $\mathcal{L^{\rm{success}}}$ computed using ground-truth values obtained from the simulated rollouts. More technical details of the training and architecture are given in Appendix~\ref{sec:arch_learning} and Table~\ref{table:policy_param}.

\subsection{Sim-to-Real Deployment}
\label{sec:tactile_sim2real}

\textbf{Vision Perception:} Our vision perception consists of point cloud and partial object pose estimates. For point-cloud construction, depth pixels are back-projected into three-dimensional points using the camera intrinsics. We filter the points by distance from the camera and downsample them to the fixed number required by the policy, then transform them from the camera frame into the policy reference frame using the camera extrinsics. This provides geometric observations of the hand--object interaction independently of whether a valid pose estimate is available.

For pose estimation, external blocking and self-occlusion by the fingers can reduce the visible object surface, degrade estimation accuracy, and cause tracking loss. We therefore combine FoundationPose~\cite{wen2024foundationpose} tracking with SAM2~\cite{kirillov2023segment}-guided re-registration to recover pose feedback after occlusion. We use object-specific empirical thresholds to determine rejection during tracking and recovery. A recovered candidate becomes a valid observation only after a subsequent tracking update passes the recovery threshold. The tracker is designed principally to handle temporary pose unavailability during occlusion and recovery. We treat accepted estimates as sufficiently accurate for control, rather than explicitly addressing large pose errors that remain marked as valid. During tracking loss, the controller retains the last valid pose observation, marks it unavailable, and records its age while manipulation continues using tactile, proprioceptive, and any remaining point-cloud feedback. Appendix~\ref{sec:appendix_pose_tracking} and Algorithm~\ref{alg:pose_tracking_recovery} detail the current implementation and policy interface.

\textbf{Tactile Perception:} To supply the contact features defined in Section~\ref{sec:student_learning} from real optical tactile sensors, we learn a mapping from tactile images to contact pose and force. This provides the policy with an explicit interaction representation shared with simulation, while avoiding the need to model the sensor's image formation and elastic deformation during policy training. We use the tactile perception procedure described in AnyRotate~\cite{pmlr-v270-yang25c}.

For data collection, each fingertip sensor is mounted on a UR5 robot and brought into contact with a flat stimulus instrumented with an ATI force/torque sensor. Tapping and shearing motions at sampled sensor poses produce different contact locations, indentation depths, and loads. We pair each tactile image with angular-pose labels $(R_x,R_y)$ obtained from the robot pose and measured force components $(F_x,F_y,F_z)$. These controlled contacts provide supervised calibration data independently of the manipulation rollouts.

We train a separate convolutional regression model for each fingertip using resized grayscale images and the corresponding pose and force labels. During deployment, the models process incoming tactile images to estimate these quantities. The policy uses the two contact-pose angles and the force magnitude $f=\|\mathbf{F}\|_2$, where $\mathbf{F}=(F_x,F_y,F_z)$. Binary contact detection combines image similarity to an unloaded reference, measured using the structural similarity index (SSIM), with a predicted-force threshold. The resulting features are combined with proprioceptive and visual observations as inputs to the student policy.

\vspace{-0.2em}
\section{System Setup}
\label{sec:system}

\textbf{Real-world: }We use a 16-DoF Allegro Hand with front-facing vision-based tactile sensors attached to each of its fingertips. We use a modified version of the DigiTac sensor~\cite{lepora2022digitac} (detailed design in Appendix~\ref{sec:hardware_design}). Each tactile sensor can be streamed asynchronously at up to 30 FPS. We use a wrist-mounted RealSense D405 to obtain RGBD images. The tactile perception models are inferred at 20\,Hz, pose tracking at 20\,Hz, and pose registration during occlusion at 5\,Hz. We also obtain point cloud data from depth images and joint data from the Allegro hand at 20\,Hz. The target joint commands from the policy are then sent to the robot hand at 20\,Hz, then to a low-level PD torque controller operating at 333\,Hz. The hand is attached to the end effector of a UR5 robot arm for different hand orientations to perform the in-hand object rotation. %

\textbf{Simulation: }We use IsaacGym \cite{makoviychuk2021isaac} for training the teacher and student policies. Each environment contains a simulated Allegro Hand with tactile sensors attached on each fingertip, and a wrist-mounted camera. Gravity is enabled for both the hand and the object. We run the simulation with timestep $dt=1/60$\,sec and policy control at 20\,Hz.

\begin{figure}[t]
\centering
\includegraphics[width=0.45\textwidth]{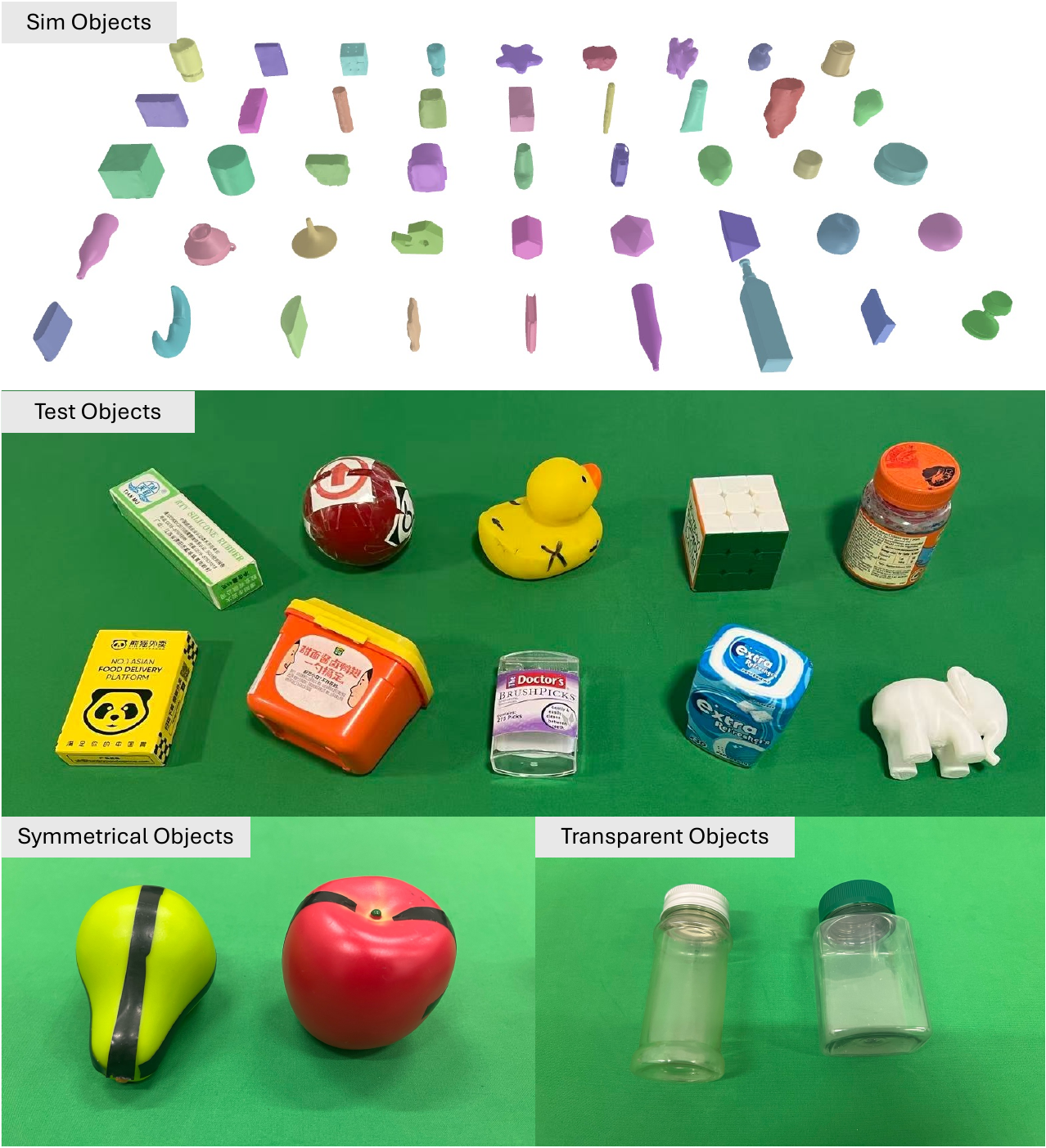}
\caption{\textit{Top:} Simulation test object set selected from ~\cite{calli2017ycb, brahmbhatt2019contactdb, downs2022google}, and Blender assets. \textit{Bottom:} Real everyday objects, including diverse shapes, textures, symmetrical, and transparent objects. }
\label{fig:object_set}
\end{figure}

\textbf{Object Set:} For training, we curate a dataset of over 200 objects drawn from YCB~\cite{calli2017ycb}, ContactDB~\cite{brahmbhatt2019contactdb}, Google Scanned Objects~\cite{downs2022google}, Blender assets, and several primitive shapes. The object set spans a wide range of geometries (including concave, elongated, flat, uniform, and non-uniform shapes) to induce diverse contact interactions and manipulation dynamics. All objects are scaled to fit within the grasp of the Allegro hand while preserving their original aspect ratios. To enable efficient collision handling in simulation, we apply convex decomposition to the object meshes. We further randomize object mass, friction coefficients, and center-of-mass locations during training. In simulation, we evaluate generalization using out-of-distribution (OOD) objects (see Figure~\ref{fig:object_set}). In real-world experiments, we select 8 objects with diverse physical properties to assess generalization of the learned policy.

\textbf{Metrics: }We run each experiment for 400 steps ($\sim$20\,secs). We use the following metrics for evaluation in simulation: \textit{{(i)~AvgSucc}} - the average number of successive target orientations reached per episode;
\textit{(ii) Reward} - the average reward received per episode. In the real world, we use: \textit{(iii) Cumulative Success Average (CSA)} - the cumulative number of successive target orientations reached per episode;
\textit{(iv) Time to Terminate (TTT)} - the time taken until the object gets stuck or falls from the grasp, leading to termination of the episode.

\section{Experiments and Analysis}
\label{sec:experiments}
First we investigate our formulation for learning general in-hand reorientation and conduct analysis on the components needed to successfully learn a general policy (Section~\ref{subsec:training_perf}). We then study the importance of different sensing modality and perform an in-depth evaluation of the policy in different extreme scenarios.  (Section~\ref{subsec:sim_results}). Finally, using the proposed sim-to-real approach, we deploy the policies in the real world on a range of different unseen objects and different noisy conditions common in real-world settings~(Section~\ref{subsec:real_results}).

\subsection{Teacher Performance}
\label{subsec:training_perf}

\begin{figure*}[t!]
    \centering
    \includegraphics[width=1\linewidth]{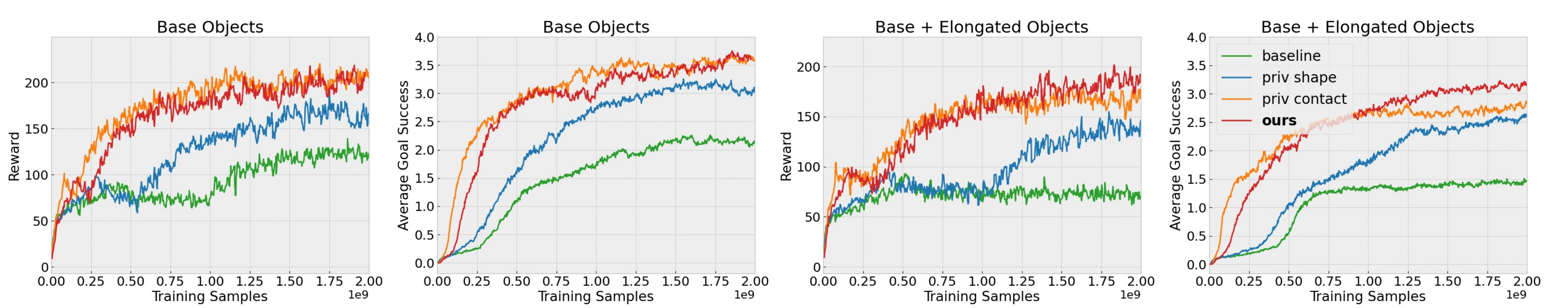}
    \vspace{-1.8em}
    \caption{Learning curve for different training object sets. \textit{Left}: Training on a base object set. \textit{Right:} Training on base and elongated object set. We report on the average reward and the average number of successive goals reached during training.}
    \label{fig:learning_curves}
\end{figure*}

\textbf{Training: } In this section, to investigate what representations are beneficial for learning general in-hand reorientation of diverse object shapes, we compare the teacher training with privileged contact and shape information against training performance without this privileged information. We train policies on two sets of objects: a base set which contains a range of uniform and nonuniform geometries and aspect ratios; and a second object set that contains the base set plus a set of long and thin rod-like objects for which the aspect ratio is large and the dimension exceeds finger tip distances. This second set is to probe if our proposed representation can be used to learn to manipulate complex and difficult-to-grasp objects. We will also compare the training performance against a baseline that uses neither privileged contact or shape information.

Across both training object sets, the agent that leverages both privileged shape and contact information achieves the best performance overall (see Figure~\ref{fig:learning_curves}). Without this information, the agent struggles to learn the task, particularly when long and thin objects are included during training. These results suggest that incorporating either privileged shape or contact information provides richer global interaction context that helps to learn a more generalizable policies, particularly for challenging object geometries.

\textbf{Evaluation: }We further compare the test-time performance of policies trained with different types of privileged information. For this analysis, all policies are trained on the full object set and evaluated on out-of-distribution (OOD) objects across four categories: uniform, non-uniform, flat, and long. Uniform objects consist of primitive shapes generated using Trimesh or Blender. Non-uniform objects include everyday items with varied geometries and moderate aspect ratios. Flat objects exhibit a high aspect ratio along a single dimension, while long objects have high aspect ratios along two dimensions. The results are summarized in Table~\ref{table:teacher_test_result}.

The benefit of incorporating both privileged contact and shape information is more evident here. The \textit{Priv. Contact + Shape} agent trained on complete privileged information outperformed other agents across all four categories of object. Privileged contact provides local contact and spatial relationship between fingertips and local object surfaces, while privileged shape provides global object geometric information. Objects that have high aspect ratios require extremely adaptive policies to handle the diverse grasp poses required to keep the object stable in different orientations. For example, for long and thin objects, stable precision grasps can only be achieved in specific hand-object configurations. Therefore, it is important to have both local and global information to achieve general in-hand manipulation. In our ablation study (Table~\ref{table:teacher_test_result}), we find that privileged shape information performs better than privileged contact information for non-uniform objects, but privileged contact information becomes more important as the object shape becomes more complex.

\subsection{Simulation Results}
\label{subsec:sim_results}

\begin{table*}[h]
\vspace{0em}
\addtolength{\tabcolsep}{-1pt}
\renewcommand{\arraystretch}{1.3}
\centering
\begin{tabular}{cC{1.1cm}C{1.15cm}C{1.1cm}C{1.15cm}C{1.1cm}C{1.15cm}C{1.1cm}C{1.15cm}}
\hline \hline
\textbf{Tactile Observation}  & \multicolumn{2}{c}{\textbf{Uniform}}  & \multicolumn{2}{c}{\textbf{Nonuniform}}  & \multicolumn{2}{c}{\textbf{Flat}} & \multicolumn{2}{c}{\textbf{Long}}  \\
& AvgSuc & Reward & AvgSuc & Reward   & AvgSuc & Reward & AvgSuc & Reward   \\ \hline
Baseline & $1.83$ & $142.93$ & $1.52$ & $114.61$  & $0.96$ & $76.25$  & $0.86$ & $68.56$ \\
Priv. Shape & $5.16$ & $355.53$ & $4.36$ & $307.07$ & $3.29$ & $246.10$ & $2.22$  & $190.42$ \\
Priv. Contact & $5.04$ & $368.94$ & $4.57$ & $335.78$ & $3.38$ & $268.91$ & $2.22$  & $222.73$ \\ \hline
\textbf{Priv. Contact + Shape} & \(\boldsymbol{5.68}\) & \(\boldsymbol{393.32}\) & \(\boldsymbol{4.93}\) & \(\boldsymbol{347.34}\) & \(\boldsymbol{3.94}\) & \(\boldsymbol{290.56}\) & \(\boldsymbol{2.84}\) & \(\boldsymbol{232.68}\) \\ \hline \hline
\end{tabular}
\vspace{.5em}
\caption{Simulation evaluation results for teacher policies trained with different privileged observations.\\ We report the average number of target rotations reached and the reward per episode. }
\label{table:teacher_test_result}
\vspace{-.5em}
\end{table*}

\begin{figure}[b!]
    \centering
    \includegraphics[width=1\linewidth]{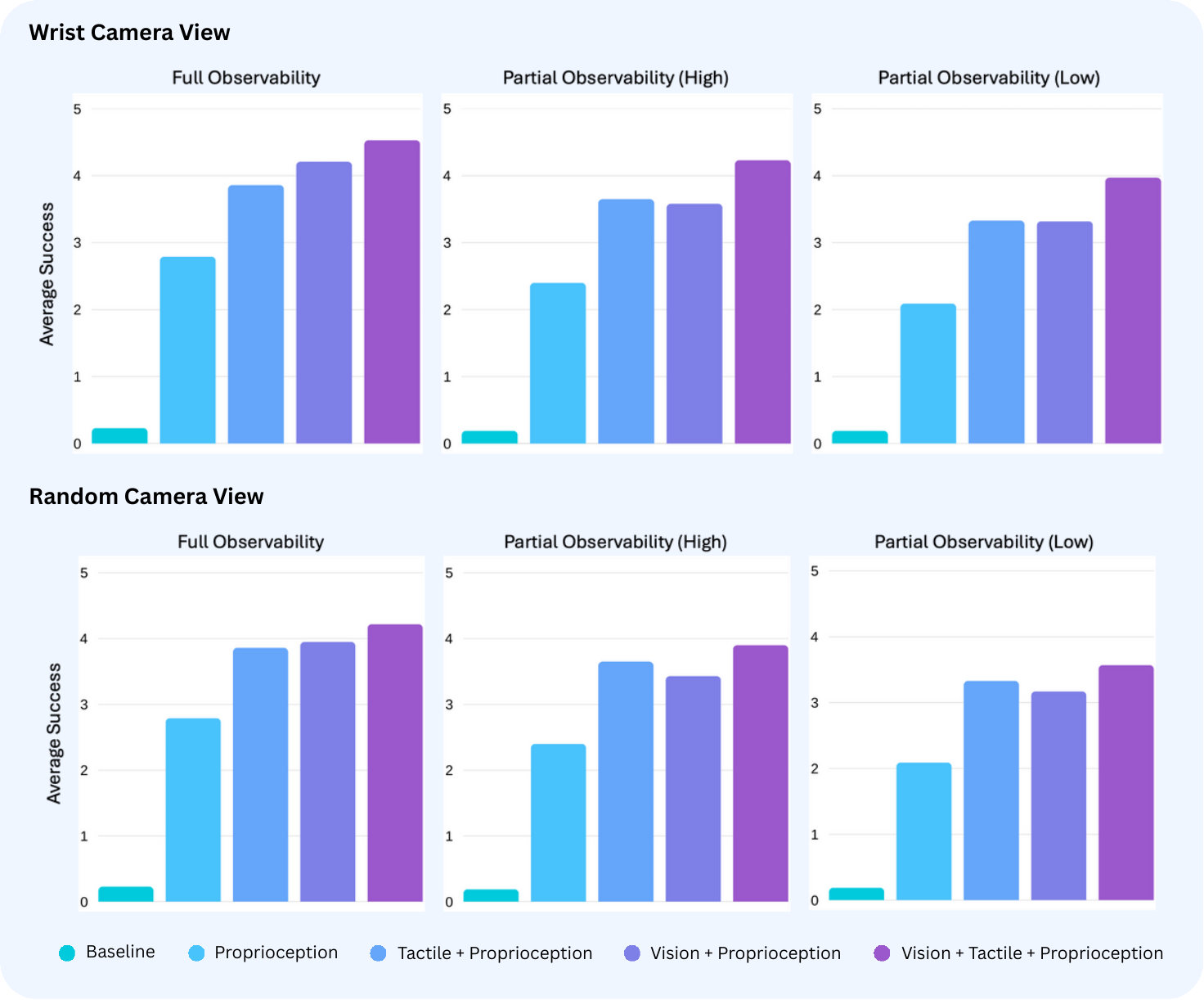}
    \vspace{-1.8em}
    \caption{Importance of the sensing modalities under distinct camera views (on mean rotation targets reached per episode). \textit{Top}: Comparing full observability and partial observability for wrist camera view. \textit{Bottom:} Comparing full observability and partial observability for randomized camera views.}
    \label{fig:sim_vision_touch}
\end{figure}

In this section, we distill the teacher policy into a student policy that relies only on real-world observations, namely partial object pose, proprioception, tactile, and vision. The importance of proprioception, tactile and vision modalities is considered for the performance of the student policy, evaluating on a set of out-of-distribution test objects (see Figure~\ref{fig:object_set}). The results are reported in Figure~\ref{fig:sim_vision_touch}.

\textbf{Baseline: } We first compare our formulation, based on relative axis–angle rotations, with the visual dexterity formulation~\cite{chen2023visual}, which relies solely on point cloud observations for general in-hand reorientation. We find that this baseline fails to learn the task, as the presence of many symmetric objects in the training set introduces visual ambiguities that cannot be resolved from point cloud observations alone.

\textbf{Different Camera Views: }We test the in-hand reorientation policies with a wrist mounted camera and random camera views under three conditions: full observability, where the agent can fully observe the object pose without distractors in the scene; high partial observability, where the agent can observe the object pose partially with high probability and with distractor object in the scene; and low partial observability, where the agent can observe object pose partially with low probability and with distractor in the scene. In the conditions where distractor objects are introduced, they are randomly positioned in the scene either in the background, or partially occluding the interaction, or fully occluding the interaction.

As shown in Figure~\ref{fig:sim_vision_touch}, augmenting proprioception with either vision or tactile sensing leads to substantially better performance than proprioception alone across all conditions, with the combined visuotactile policy achieving the highest overall performance. Under low visual noise, vision-based policies perform comparably to the visuotactile policy. However, as visual noise increases, the performance of vision-only policies degrades significantly, whereas the tactile-only policy remain unaffected. By integrating both vision and tactile sensing, the visuotactile policy effectively combines the strengths of each modality, maintaining robust performance across varying levels of visual disturbance.

\begin{table}[b!]
\vspace{0em}
\addtolength{\tabcolsep}{-1pt}
\renewcommand{\arraystretch}{1.3}
\centering
\begin{tabular}{cC{1.15cm}C{1.15cm}C{1.15cm}C{1.15cm}}
\hline \hline
\textbf{Observation}  & \multicolumn{2}{c}{\textbf{No Observability}}  & \multicolumn{2}{c}{\textbf{Occlusion}}  \\
& AvgSucc & Reward & AvgSucc & Reward     \\ \hline
Proprioception & $1.24$ & $130.41$ & $1.24$ & $130.41$  \\
Tactile & $3.18$ & $264.86$ & \(\boldsymbol{3.18}\) & $264.86$  \\
Vision & $3.73$ & $296.38$ & $1.15$ & $104.81$  \\ \hline
\textbf{Vision Tactile} & \(\boldsymbol{4.42}\) & \(\boldsymbol{335.70}\) & $3.15$ & \(\boldsymbol{266.55}\) \\ \hline \hline
\end{tabular}
\vspace{.5em}
\caption{Student policies trained with distinct sensing modalities under two extreme vision conditions: (i) No observability, with no object pose information, and (ii) Occlusion, also with the robot–object interaction removed from the camera view.}
\vspace{-.5em}
\label{table:extreme_cases}
\end{table}

\textbf{Extreme Cases: }We further evaluate agent performance under two extreme sensing conditions. The first is zero observability, in which object pose information is entirely unavailable. This scenario arises in real-world settings when objects cannot be reliably tracked due to symmetry, challenging surface properties that degrade depth perception, or the absence of accurate textured meshes. Under zero observability, the agent can still execute axis–angle rotations by conditioning on relative rotation goals; however, without full object pose feedback, it may fail to reach the exact target orientation. The second extreme condition is full occlusion, where neither object pose nor point cloud observations are available, simulating complete visual occlusion of the camera. In this setting, the agent must rely exclusively on tactile sensing and proprioceptive feedback to perform in-hand reorientation. Results are shown in Table~\ref{table:extreme_cases}.

We observe that, in the absence of object pose information, reorientation performance remains stable when smaller relative rotation goals are provided. Accordingly, in this experiment we evaluate relative axis–angle rotations (range [0,90] degrees). Under the zero observability scenario, vision-based modalities continue to improve performance over tactile and proprioceptive sensing alone. Even without explicit object pose estimates, visual input provides implicit information about object geometry and the spatial relationship between the object and fingertips. In contrast, under the occlusion scenario, vision no longer provides any benefit and tactile sensing becomes the dominant modality. In this regime, the performance of vision-only policies reduces to that of the proprioception policy, while the visuotactile policy converges to the performance of the tactile-only policy. These results indicate that our student training formulation and policy architecture successfully capture the complementary strengths of vision and tactile sensing, enabling robust behavior under severe visual degradation.

\begin{table*}[t]
    \centering
    {\scriptsize\renewcommand{\arraystretch}{1.2}
    \vspace{0pt}
    \begin{adjustbox}{width=\linewidth} %
    \begin{tabular}{cC{1.15cm}C{1.15cm}C{1.15cm}C{1.15cm}C{1.15cm}C{1.15cm}C{1.15cm}C{1.15cm}C{1.15cm}C{1.15cm}C{1.15cm}C{1.15cm}C{1.15cm}}
    \hline \hline
    \textbf{Observation} & \multicolumn{2}{c}{\textbf{Ball}}  & \multicolumn{2}{c}{\textbf{Container}}  & \multicolumn{2}{c}{\textbf{Elephant}}  &  \multicolumn{2}{c}{\textbf{Doctor Pick}} &  \multicolumn{2}{c}{\textbf{Thin Box}} \\
     & CSA & TTT(s) & CSA & TTT(s)   & CSA   & TTT(s)   & CSA     & TTT(s) & CSA     & TTT(s)  \\ \hline
    Proprioception
    & $1.25_{\pm1.4}$ & $9.9_{\pm5.3}$
    & $0.63_{\pm1.1}$ & $8.6_{\pm4.9}$
    & $0.75_{\pm1.0}$ & $8.6_{\pm3.9}$
    & $0.5_{\pm0.7}$ & $12.3_{\pm6.8}$
    & $0.5_{\pm1.0}$ & $10.1_{\pm6.8}$ \\

    Tactile
    & $4.62_{\pm0.9}$ & \(\boldsymbol{20.0_{\pm0.0}}\)
    & $2.00_{\pm1.1}$ & \(\boldsymbol{20.0_{\pm0.0}}\)
    & $1.50_{\pm0.5}$ & $11.4_{\pm3.5}$
    & $1.88_{\pm0.8}$ & $17.8_{\pm4.3}$
    & $0.38_{\pm0.7}$ & $12.4_{\pm6.9}$ \\

    Vision
    & $4.69_{\pm1.0}$ & $19.3_{\pm2.1}$
    & \(\boldsymbol{3.69_{\pm0.9}}\) & $19.5_{\pm1.5}$
    & $2.44_{\pm1.7}$ & $12.9_{\pm7.1}$
    & $3.25_{\pm1.0}$ & $19.2_{\pm2.4}$
    & \(\boldsymbol{1.75_{\pm1.2}}\) & $15.7_{\pm6.2}$ \\ \hline

    \textbf{Vision Tactile}
    & \(\boldsymbol{5.13_{\pm0.3}}\) & \(\boldsymbol{20.0_{\pm0.0}}\)
    & $3.38_{\pm0.7}$ & \(\boldsymbol{20.0_{\pm0.1}}\)
    & \(\boldsymbol{3.10_{\pm1.2}}\) & \(\boldsymbol{17.9_{\pm3.1}}\)
    & \(\boldsymbol{3.38_{\pm0.9}}\) & \(\boldsymbol{19.5_{\pm1.2}}\)
    & \(\boldsymbol{1.75_{\pm1.5}}\) & \(\boldsymbol{20.0_{\pm0.0}}\) \\ \hline \hline
    \textbf{Observation} & \multicolumn{2}{c}{\textbf{Rubiks Cube}}  & \multicolumn{2}{c}{\textbf{Gum Box}}  & \multicolumn{2}{c}{\textbf{Pill Bottle}}  &  \multicolumn{2}{c}{\textbf{Rubber Duck}}  &  \multicolumn{2}{c}{\textbf{Long Box}} \\
     & CSA & TTT(s) & CSA & TTT(s)   & CSA   & TTT(s)   & CSA     & TTT(s) & CSA     & TTT(s)  \\ \hline
    Proprioception
    & $0.13_{\pm0.3}$ & $7.5_{\pm3.6}$
    & $0.25_{\pm0.4}$ & $7.0_{\pm2.3}$
    & $0.50_{\pm0.7}$ & $9.5_{\pm5.2}$
    & $1.25_{\pm1.0}$ & $11.5_{\pm7.3}$
    & $0.38_{\pm0.5}$ & $12.5_{\pm6.9}$ \\

    Tactile
    & $1.63_{\pm1.4}$ & $15.5_{\pm5.1}$
    & $1.56_{\pm1.0}$ & $14.7_{\pm5.7}$
    & $2.44_{\pm1.2}$ & $19.6_{\pm1.1}$
    & $1.88_{\pm1.1}$ & \(\boldsymbol{15.9_{\pm4.9}}\)
    & $0.25_{\pm0.4}$ & $12.5_{\pm8.0}$ \\

    Vision
    & $1.69_{\pm0.8}$ & $13.2_{\pm5.7}$
    & $2.13_{\pm1.4}$ & $14.9_{\pm5.9}$
    & $3.13_{\pm1.0}$ & $19.1_{\pm2.7}$
    & $1.63_{\pm1.2}$ & $11.2_{\pm6.5}$
    & $0.5_{\pm0.5}$ & $14.6_{\pm7.5}$ \\ \hline

    \textbf{Vision Tactile}
    & \(\boldsymbol{2.81_{\pm0.9}}\) & \(\boldsymbol{20.0_{\pm0.0}}\)
    & \(\boldsymbol{2.56_{\pm1.2}}\) & \(\boldsymbol{19.5_{\pm1.5}}\)
    & \(\boldsymbol{3.19_{\pm1.0}}\) & \(\boldsymbol{20.0_{\pm0.0}}\)
    & \(\boldsymbol{2.38_{\pm1.2}}\) & $15.8_{\pm4.1} $
    & \(\boldsymbol{0.88_{\pm0.6}}\) & \(\boldsymbol{19.9_{\pm0.2}}\) \\ \hline \hline
    \end{tabular}
    \end{adjustbox}}
    \vspace{.5em}
    \caption{Real-world results of the deployed policies trained on different sensing modalities for different objects. We report on cumulative success average (CSA) and time to terminate (TTT) per episode. }
    \vspace{-1.5em}
    \label{table:real_results}
\end{table*}

\begin{figure}[t]
\centering
\includegraphics[width=0.48\textwidth]{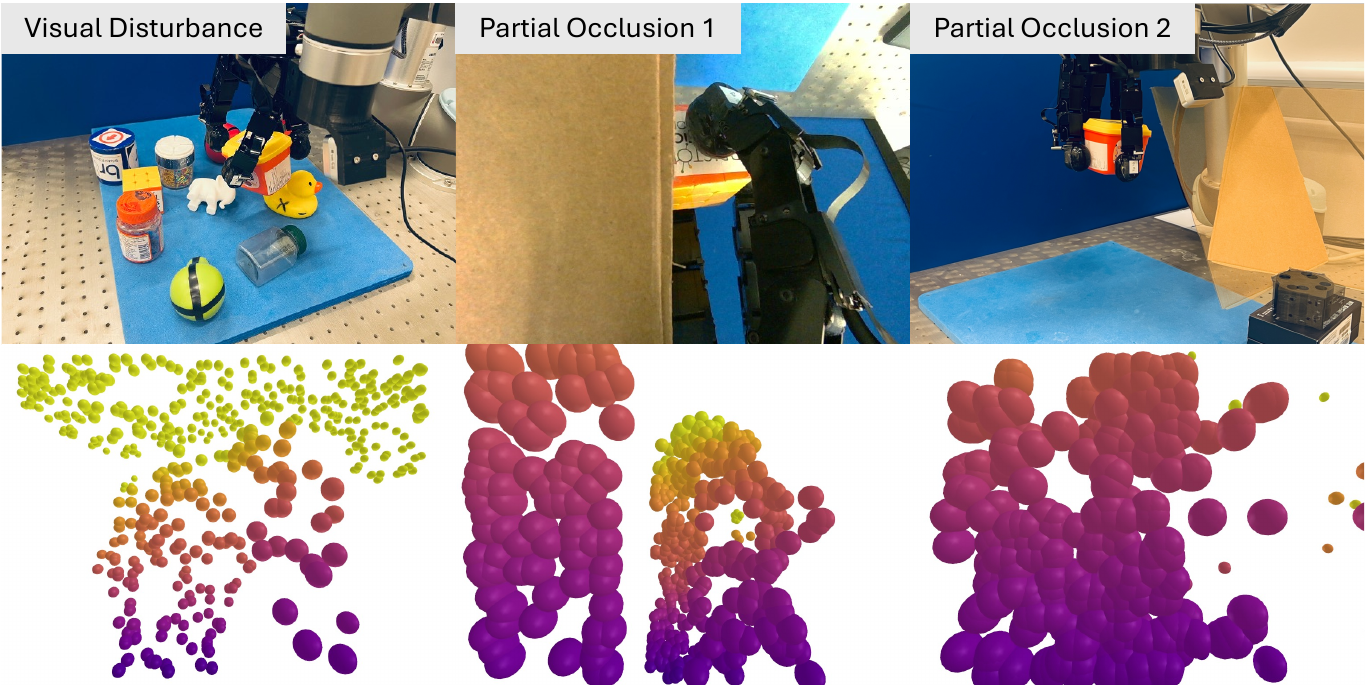}
\caption{Different real-world noisy vision sensing scenarios include; visual disturbance with background noise (left), partial occlusion of the object-hand interaction (middle), and dynamic occlusion where the interaction is intermmitantly blocked from camera's view (right). We also show the corresponding point cloud used as visual observation for the policy.}
\label{fig:vision_noise}
\end{figure}

\subsection{Real-world Results}
\label{subsec:real_results}

\begin{figure*}[t!]
    \centering
    \includegraphics[width=0.8\linewidth]{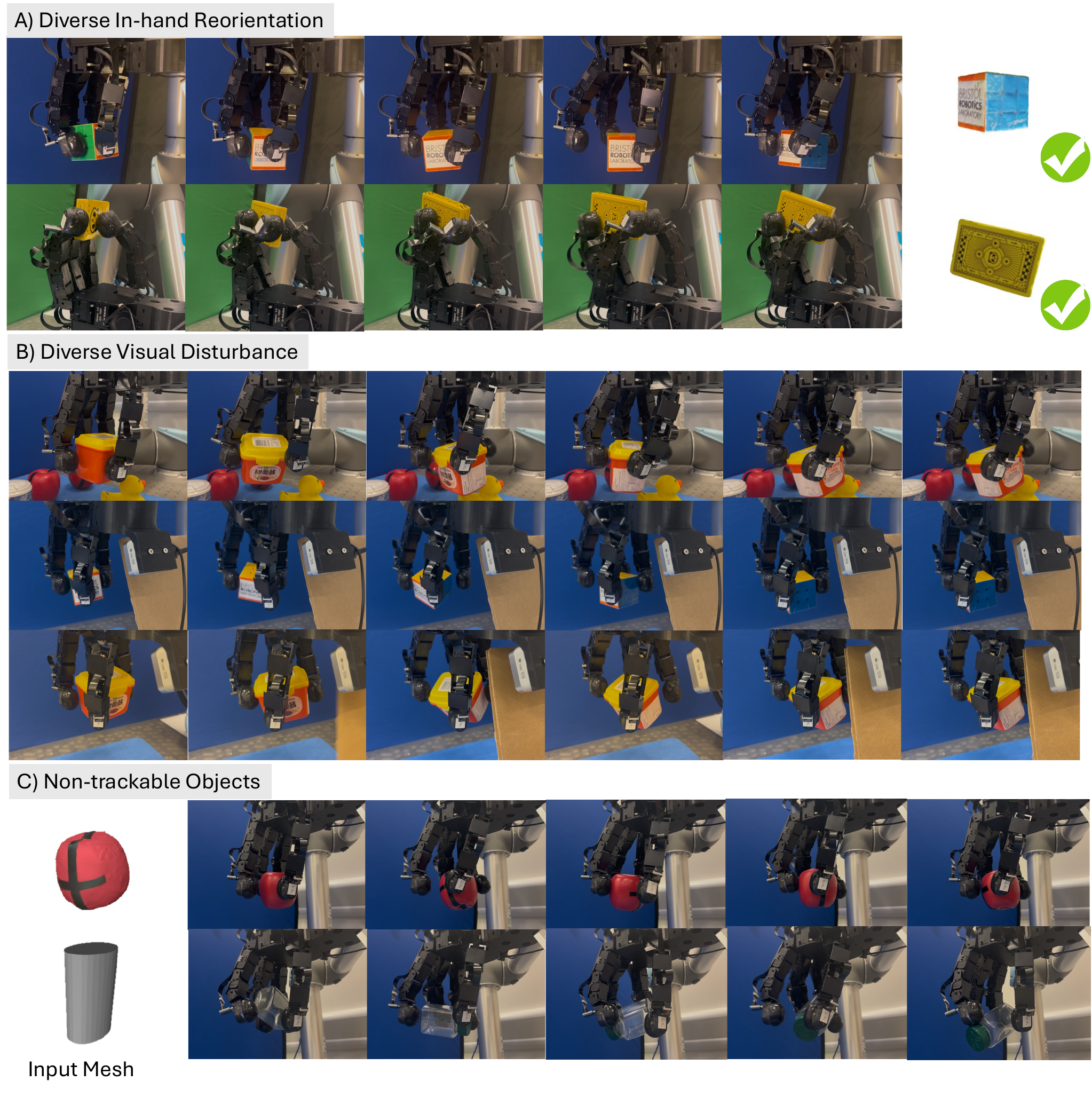}
    \vspace{-.5em}
    \caption{Real-world experiments where the visuo-tactile policy is deployed in a diverse range of unseen scenarios: A) In-hand reorientation of a Rubik's cube in palm-down configuration, and thin box in palm-up configuration; B) In-hand reorientation with three different types of visual noise applied to the environment in palm-down configuration (setups shown in Figure~\ref{fig:vision_noise}); C) Axis-angle in-hand reorientation of non-trackable objects (symmetric and see-through) in the palm-down configuration.}
    \label{fig:final_experiment}
    \vspace{-0em}
\end{figure*}

\subsubsection{Quantitative Results}
In this section, we deploy the student policy, trained with a wrist-mounted camera, to the real world using the proposed occlusion-aware pose tracking and tactile perception models. Experiments are conducted on ten objects with diverse physical properties, evaluated under both palm-up and palm-down configurations for axis-aligned $(x, y, z)$ and random axis-angle rotations. Although the experimental scene is free of external visual distractors, self-occlusion frequently occurs due to overlapping fingers within the camera view. Quantitative results are reported in Table~\ref{table:real_results}.

In real-world experiments, the learned policies are able to continuously manipulate objects toward randomly sampled goal orientations across different hand directions using fingertip precision grasps. We find that the visuotactile policy achieves the strongest overall performance. Vision provides critical global object information, particularly for more complex geometries, enabling more adaptive manipulation strategies. Tactile sensing, in contrast, plays a key role in maintaining stable grasps: an effect that is especially pronounced in the palm-down configuration, where unstable contacts can quickly lead to unrecoverable failures such as dropping the object. With rich tactile feedback, the agent can adjust its grasp online based on contact information to preserve stability over long horizons, enabling continuous in-hand manipulation in scenarios where vision alone may fail. By combining vision and tactile modalities, the policy maintains both adaptability and robustness when manipulating a diverse range of object shapes under noisy real-world conditions (frames during in-hand reorientation of example objects shown in Figure \ref{fig:final_experiment}A).

\subsubsection{Qualitative Results}
In the previous experiments, we evaluated the in-hand reorientation policy on unseen objects under ideal visual conditions. In this section, we deploy the policy across a range of highly noisy scenarios to demonstrate its robustness and its ability to handle diverse and challenging situations. We show that our proposed formulation, together with visual domain randomization, enables these capabilities.

\textbf{Noisy Vision Sensing:}
We evaluate the effectiveness of our visual domain randomization under three types of visual noise: (i) Visual disturbance, where background clutter is introduced through additional objects that interfere with the point cloud observations, representing common real-world manipulation scenarios in cluttered environments; (ii) Partial occlusion 1, where the hand–object interaction is partially occluded by blocking the wrist-mounted camera, introducing significant noise into the point cloud and increasing the likelihood of pose tracking failure; (iii) Partial occlusion 2, where the camera view is intermittently fully blocked. During these periods, neither object pose estimates nor point cloud observations are available, forcing the policy to rely on proprioception and tactile sensing to continue the task. See Figure~\ref{fig:vision_noise} for the experiment setup with corresponding point cloud observation.

We find that our policy is robust to all evaluated scenarios. In contrast, a policy trained without visual domain randomization quickly becomes out-of-distribution, often getting stuck or dropping the object. Consistent with our simulation results, under extreme visual noise, our policy continues to perform in-hand reorientation despite significant uncertainty. We also observe that the internal state predictor is particularly beneficial when pose tracking is lost near the goal, as it provides a reliable signal for task completion (frames of the policy rollouts are shown in Figure~\ref{fig:final_experiment}B).

\textbf{Inaccurate Pose Tracking:}
In real-world settings, reliable pose tracking is not always feasible due to difficulties in obtaining accurate object meshes or the presence of visual ambiguities. This is particularly common for objects with geometric or texture symmetries, low or absent texture, or reflective and transparent surfaces. Despite these challenges, in-hand manipulation of such objects remains an important and practical capability. In this experiment, we demonstrate that our policy can successfully perform in-hand reorientation even under these conditions.

We conduct these experiments on both symmetric and transparent objects. The policy is provided with an approximate mesh and an initial pose estimate obtained via pose registration, and is then commanded to execute an axis–angle rotation without further pose tracking. For symmetric objects, accurate mesh can be obtained and used directly by the policy. For transparent objects, where mesh reconstruction is challenging, we approximate the geometry using a cylinder with matching dimensions. Our results show that the visuo-tactile policy can continue to perform in-hand reorientation despite the absence of pose tracking and accurate object mesh. This further highlights the generality of our in-hand reorientation formulation: with multimodal sensing alone, we are able to generate a range of in-hand manipulation skills across diverse objects (sample rollouts shown in Figure~\ref{fig:final_experiment}C).

\section{Conclusion and Limitations}
\label{sec:conclusion}

In this paper, we demonstrated a general in-hand reorientation policy that integrates vision and tactile sensing to manipulate a diverse set of objects under uncertain real-world conditions. Our results showed that under minor visual disturbances, vision can still provide coarse spatial context that facilitates the manipulation of complex object geometries, while tactile sensing supplies fine-grained contact information that improves policy reliability. Under severe visual degradation, tactile feedback remains a critical modality for maintaining in-hand stability and enabling continued manipulation.

Through real-world experiments, we observed that objects with high aspect ratios, such as flat or elongated shapes, are particularly challenging to manipulate due to rapid changes in grasp configuration during reorientation. Although simulation results indicate that such objects can be handled within our proposed framework, a residual sim-to-real gap still affects the responsiveness of the learned policy. Addressing this gap through improved system identification or the incorporation of real-world data represents an important direction for future work. Finally, while this study focuses on object reorientation toward a target rotation, a more general formulation of in-hand manipulation would involve repositioning objects to arbitrary 6D poses relative to the hand, naturally encompassing additional primitives such as in-hand translation, and extending the capabilities towards practical object and tool manipulation.

\bibliographystyle{unsrt}
\bibliography{references}

\appendices

\section{Observations and Privileged Information}
\label{sec:appendix_observations}
In our training pipeline, the policy observation $O_t$ is used during teacher RL training, student distillation and deploying the student policy. The privileged information is used during the teacher policy training with RL and is also used to provide target latent vector $\hat{z}$ during student distillation, but is no longer required during deployment.

We adopt the simulated contact sensing method proposed in \cite{pmlr-v270-yang25c} as tactile observations for the policy input. These consist of fingertip contact information derived from the collision mesh, including binary contact signals, contact pose, and contact force magnitude. Point cloud observations are obtained by projecting depth images from a simulated camera using its intrinsic and extrinsic parameters. Specifically, we use $128 \times 128$ depth images and apply farthest point sampling~\cite{ravi2020pytorch3d} to generate the point cloud observations in simulation.

In addition to observations available in the real world, we incorporate privileged information during teacher training to improve the sample efficiency of learning the state-based policy. The task is formulated using the object pose relative to the goal, including relative position and orientation. We also provide orientation deltas to convey information about object angular velocity, along with the object mass.

As in-hand reorientation is driven by contact and physical interaction, incorporating privileged contact information significantly improves training performance. This includes fingertip–object contacts, non-fingertip object contacts, and distances between the fingertips and the object mesh. Together, these signals provide direct contact cues and capture the spatial relationship between the robot hand and the object.

The full list of policy observations $o_t$ and privileged information $x_t$ used for the training pipeline is presented in Tables~\ref{table:obs_info} and \ref{table:priv_info} respectively

\begin{table}[h]
\centering
{\small %
\renewcommand{\arraystretch}{1.2}
\begin{tabular}{ccc}
\hline \hline
\textbf{Name} & \textbf{Symbol} & \textbf{Dimensions}\\
\hline
\multicolumn{3}{c}{\textbf{Proprioception}} \\
Joint Position & $q$ & 16 \\
Fingertip Position & $f^p$ & 12  \\
Fingertip Orientation & $f^o$  & 16  \\
Previous Action & $a_{t-1}$  & 16 \\
Target Joint Positions & $\Bar{q}$ & 16 \\
\multicolumn{3}{c}{\textbf{Tactile}} \\
Binary Contact & $c$ & 4 \\
Contact Pose & $P$ & 8 \\
Contact Force Magnitude & $F$ & 4 \\
\multicolumn{3}{c}{\textbf{Vision}} \\
Point Cloud & $\mathcal{P}^c$ & (500, 3) \\
\multicolumn{3}{c}{\textbf{Partial Object}} \\
Observability Bool  & $o^{\mathrm{ori}}$ & 1\\
Partial Relative Orientation  & $\Tilde{q}^{o}$ & 4\\
Time from Last Seen & $\tau^{\mathrm{ori}}$ & 1\\
\hline \hline
\end{tabular}}
\caption{Full list of observations $o_t$ available in simulation and the real world used for teacher and student policy. }
\label{table:obs_info}
\vspace{0em}
\end{table}

\begin{table}[h]
\centering
{\small %
\renewcommand{\arraystretch}{1.2}
\begin{tabular}{ccc}
\hline \hline
\textbf{Name} & \textbf{Symbol} & \textbf{Dimensions}\\
\hline
\multicolumn{3}{c}{\textbf{Object-Goal Information}} \\
Relative Position & $p_g$ & 3 \\
Relative Orientation & $r_g$ & 4 \\
Delta Orientation & ${\Delta r}$  & 3  \\
Mass & $m_o$  & 1 \\
\multicolumn{3}{c}{\textbf{Privileged Contacts}} \\
Binary Fingertip Contacts & $\hat{c}$  & 4  \\
Fingertip Contact Forces & $\hat{f^c}$ & 12 \\
Fingertip Contact Force Magnitude &  $||\hat{f^c}||$ & 4 \\
Fingertip Distance Vector & $d^{\mathrm{tip}} $ & 12 \\
Fingertip Distance Magnitude & $||d^{\mathrm{tip}}|| $ & 4 \\
Binary Nontip Contacts &$c^{\mathrm{nt}}$ & 16 \\
Nontip Contact Forces & $f^{\mathrm{nt}}$ & 48 \\
Nontip Contact Force Magnitude  & $||f^{\mathrm{nt}}||$ & 16 \\
\multicolumn{3}{c}{\textbf{Privileged Shape}} \\
Object Point Cloud & $\mathcal{P}^o$  & (100, 3)  \\
\hline \hline
\end{tabular}}
\caption{Full list of privileged information $x_t$ only available in simulation. }
\label{table:priv_info}
\vspace{-3em}
\end{table}

\section{Reward Function}
\label{sec:reward}

\subsection{Base Reward}
We use the following reward function for learning general in-hand object reorientation:
\begin{equation}\label{eq:full_reward}
        r = r_{\rm goal} + r_{\rm contact} + r_{\rm stable} + r_{\rm terminate}, \\
\end{equation}
where,
\begin{align*}
    \begin{split}
        &r_{\rm goal} = \lambda_{\rm kp}r_{\rm kp} + \lambda_{\rm bonus} r_{\rm bonus}, \\
        &r_{\rm contact} = \lambda_{\text{rew}}(\lambda_{\rm gc} r_{\rm gc} + \lambda_{\rm bc} r_{\rm bc}),\\
        &r_{\rm stable} = \lambda_{\text{rew}}(\lambda_{\omega} r_{\omega} + \lambda_{\rm pose}r_{\rm pose} + \lambda_{\rm work}r_{\rm work} \\
        &\hspace{3em} + \lambda_{\rm torque}r_{\rm torque}), \\
        &r_{\rm terminate} = \lambda_{\rm penalty} r_{\rm penalty}\
    \end{split}
\end{align*}

The key terms for defining the object reorientation objective are $r_{\rm goal}$. The episode is completed successfully if the object is held at the goal orientation for 1 second. We include contact terms to encourage fingertip dexterity and tactile sensing. We also include various stability terms to obtain natural-looking policies and aid the sim-to-real transfer. In the following, we explicitly define each term of the reward function.

\textit{Keypoint Distance Reward:}
\begin{equation}
    r_{\rm kp} = \frac{d_{\rm kp}}{(e^{ax} + b + e^{-ax})}
\end{equation}
where the keypoint distance $kp_{\rm dist} = \frac{1}{N} \sum^{N}_{i=1} ||k^{\rm o}_i - k^{\rm g}_i||$, $k^o$ and $k^g$ are keypoint positions of the object and goal respectively. We use $N = 6$ keypoints placed 5\,cm from the object origin in each of its principle axes, and the parameters $a = 50$, $b=2.0$.
\vspace{1mm}

\textit{Goal Bonus Reward:}
\begin{equation}
    r_{\rm bonus} =
    \begin{cases}
        1 \quad {\rm if} \ kp_{\rm dist} < d_{\rm tol}  \\
        0 \quad  \text{otherwise} \\
    \end{cases}
\end{equation}
where we use a keypoint distance tolerance $d_{\rm tol}$ to determine when a goal has been reached.
\vspace{1mm}

\textit{Good Contact Reward:}
\begin{equation}
    r_{\rm gc} =
    \begin{cases}
        n_{\text{tip\_contact}}-1 \quad \text{if $n_{\text{tip\_contact}} \geq 2$}  \\
        0 \quad  \text{otherwise} \\
    \end{cases}
\end{equation}
where $n_{\text{tip\_contact}} = \text{sum}(c)$. This is a dense rewards the agent if the number of tip contacts is greater or equal to 2 to encourage stable grasping contacts.
\vspace{1mm}

\textit{Bad Contact Penalty:}
\begin{equation}
    r_{\rm bc} =
        n_{\text{non\_tip\_contact}}
\end{equation}
where $n_{\text{non\_tip\_contact}}$ is defined as the sum of all contacts with the object that is not a fingertip. We accumulate all the contacts in the simulation to calculate this penalty.

\vspace{1mm}

\textit{Angular Velocity Penalty:}
\begin{equation}
    r_{\omega} = -\min(||{\omega_o}|| - \omega_{\max}, 0)
\end{equation}
where the maximum angular velocity $\omega_{\max} = 0.6$. This term penalises the agent if the angular velocity of the object exceeds the maximum.

\vspace{1mm}

\textit{Pose Penalty:}
\begin{equation}
    r_{\rm pose} = - ||q - q_0||
\end{equation}
where $q_{0}$ is the joint positions for some canonical grasping pose.
\vspace{1mm}

\textit{Work Penalty:}
\begin{equation}
    r_{\rm work} = -\tau^T \Bar{q}
\end{equation}

\vspace{1mm}
\textit{Torque Penalty:}
\begin{equation}
    r_{\rm work} = -||\tau||
\end{equation}
where in the above $\tau$ is the torque applied to the joints during an actioned step.

\vspace{1mm}
\textit{Termination Penalty: }
\begin{equation}
r_{\rm terminate} =
   \begin{cases}
        -1 \quad  (k\,p_{\rm dist} > d_{\max}) \ {\rm or} \ ({\hat{k}_o > \hat{k}_{\max}}) \\
        0 \quad  {\rm\ otherwise} \\
    \end{cases}
\end{equation}
We also enforce early termination if the object falling out of grasp, for which we use the maximum keypoint distance of $d_{\max} = 0.1$. The corresponding weights for each reward term is: $\lambda_{\rm kp} = 3.0$, $\lambda_{\rm bonus} = 50.0$, $\lambda_{\rm gc} = 0.05$, $\lambda_{\rm bc} =0.05$, $\lambda_{\omega} = 0.2$, $\lambda_{\rm pose} = 0.05$, $\lambda_{\rm work} = 0.5 $, $\lambda_{\rm torque} = 0.5$, $\lambda_{\rm penalty} = 20.0$.

\section{Domain Randomization}
\label{sec:domain_random}

In addition to the initial grasping pose, and hand orientation, we also include domain randomization during teacher and student training to improve sim-to-real performance (shown in Table~\ref{table:domain_randomizaton}).

For successful sim-to-real transfer, it's important that the sensory data using for training matches the readings obtained using real-world sensors. For tactile observations, since the real-world sensor is soft and undergo elastic deformation during contact while simulation is rigid-body, we apply scaling and exponential smoothing factors to simulate the response of a real sensor. For more detail, we refer to~\cite{pmlr-v270-yang25c}.

\subsection{Visual Observation Randomization}
Our visual observation randomization scheme models selected disturbances encountered by the RGB-D camera and pose tracker during deployment. It combines point-cloud corruption with pose observation noise and availability randomization. These form the visual component of the broader domain randomization used during training.

\textbf{Point-cloud observation randomization:} Following established visual sim-to-real approaches~\cite{chen2023visual,qi2023general}, we perturb camera viewpoint and add measurement noise. We also randomly replace a fraction of point observations. To model clutter and occlusion through the rendering process, we generate convex distractor meshes using Trimesh from randomly sampled points and place them around the hand--object interaction region. Their geometry and placement vary between episodes, while each scene remains fixed within an episode. The resulting observations contain spatially structured disturbances in addition to point-level corruption.

\textbf{Pose observation noise and availability randomization:} We apply static offsets, time-varying noise, and temporal delay to pose observations. We additionally randomize their availability using a pose probability and an availability duration, exposing the student to interrupted pose feedback. During unavailable intervals, the last observed pose is retained together with its availability indicator and age. This randomization changes the information supplied to the policy rather than the object's physical pose. Table~\ref{table:domain_randomizaton} lists the perturbation parameters.

\begin{table}[h]
\addtolength{\tabcolsep}{-1pt}
\vspace{0em}
\centering
{\small
\renewcommand{\arraystretch}{1.2}
\begin{tabular}{lc}
\hline \hline
\multicolumn{2}{c}{\textbf{Object}} \\
\hline
Mass (kg) & $\equiv\mathcal{U}(0.025, 0.20)$ \\
Friction & $\equiv\mathcal{U}(0.3, 3.0)$ \\
Center of Mass (m) & $\equiv \mathcal{U}(-0.01, 0.01)$ \\
Disturbance: Scale & 2.0 \\
Disturbance: Probability & 0.25 \\
Disturbance: Decay & 0.99 \\
Point Cloud Scale & $\times \mathcal{U}(0.9, 1.1)$\\
\hline
\multicolumn{2}{c}{\textbf{Robot}} \\
\hline
PD Controller: Stiffness & $\times \mathcal{U}(0.9, 1.1)$ \\
PD Controller: Damping & $\times \mathcal{U}(0.9, 1.1)$ \\
Observation: Joint Noise & 0.02 \\
Observation: Fingertip Position Noise & 0.005 \\
Observation: Fingertip Orientation Noise & 0.01 \\
\hline
\multicolumn{2}{c}{\textbf{Tactile}} \\
\hline
Pose Clip Range & [-60, 60] degrees \\
Pose Scale Factor & 0.5 \\
Pose Noise & 0.0174 \\
Force Clip Range & [-6.0, 6.0] N \\
Force Scale Factor & 0.5 \\
Force Noise & 0.1 \\
Force Smoothing Ratio & 0.5 \\
\hline
\multicolumn{2}{c}{\textbf{Vision}} \\
\hline
\multicolumn{2}{l}{\textbf{Partial Object Pose:}} \\
Static Pos Noise & 0.01 \\
Static Orn Noise & 0.025 \\
Random Pos Noise   & 0.005 \\
Random Orn Noise   & 0.01 \\
Pose Probability        & [0.0, 0.1] \\
Pose Delay       & [0, 0.1] seconds \\
Pose Duration    & [0, 0.5] seconds \\
\multicolumn{2}{l}{\textbf{Point Cloud:}} \\
Camera Pos Noise & 0.01 \\
Camera Rot Noise & 0.05 \\
Points Pos Noise & 0.002 \\
Random Replace Ratio & 0.02 \\
\hline \hline
\end{tabular}}
\vspace{0.5em}
\caption{Simulation domain randomization parameters.}
\label{table:domain_randomizaton}
\vspace{-2em}
\end{table}

\section{Architecture and Policy Training}
\label{sec:arch_learning}

The network architecture and training hyperparameters are summarized in Table~\ref{table:policy_param}. During teacher training, we incorporate privileged shape information by sampling a set of farthest points on the object mesh and transforming the resulting point cloud using the object pose at each timestep. This point cloud is encoded using a PointNet. Additional privileged features are encoded using a multi-layer perceptron (MLP), and the resulting latent representations are concatenated and provided as input to the policy.

For the student, we employ two separate PointNet encoders for point cloud processing: one for the partial point cloud obtained from the depth camera, and another for the goal point cloud, i.e., the object point cloud transformed into the target orientation. Tactile and proprioceptive observations are aggregated over a temporal window and encoded using a temporal transformer, which also incorporates partial object pose information. The visual features and temporal observation embeddings are then fused using a multimodal transformer, trained to reconstruct the teacher’s privileged latent representation. The student policy is trained using a negative log-likelihood action loss, $\mathcal{L}{a} = - \log p(a \mid \hat{a})$, together with a latent reconstruction loss, $\mathcal{L}{z} = | \hat{z} - z |_2^2$.

In addition to policy learning, the student is trained to predict the current object orientation and a binary success indicator. These predictions are obtained by decoding the multimodal transformer output using separate MLP heads, providing useful auxiliary signals during deployment.

For object orientation estimation, we adopt the 6D rotation representation~\cite{zhou2019continuity} and predict the relative rotation $\hat{\Delta R}$ with respect to the last observed pose. The corresponding geodesic loss is defined as
\begin{equation}
L_{\text{rot}} = \arccos\left( \frac{\mathrm{Tr}(\Delta R^\top \hat{\Delta R}) - 1}{2} \right),
\end{equation}
where $\Delta R$ denotes the ground-truth relative rotation obtained from simulation.

In practice, we found that this formulation alone produces noisy predictions. To improve stability, we introduce a confidence-weighted loss with an additional regularization term:
\begin{equation}
\mathcal{L_{\rm rotation}} = L_{\mathrm{rot}} \, c - w \log(c)
\end{equation}
where $c$ represents the predicted confidence and $w$ is a weighting coefficient for the regularization term.

The success prediction is trained using a binary cross-entropy loss with logits, with the success indicator $\hat{s}$ computed using the keypoint tolerance $\mathrm{kp}_{\mathrm{dist}} < d$:
\begin{equation}
\mathcal{L}_{\text{success}} = \mathrm{BCEWithLogits}(\hat{s}, s).
\end{equation}

\begin{table}[t]
\addtolength{\tabcolsep}{-1pt}
\centering
{\small
\renewcommand{\arraystretch}{1.2}
\begin{tabular}{lc}
\hline \hline
\multicolumn{2}{c}{\textbf{Teacher}} \\
\hline
Priv Hidden Units &  [256, 128] \\
Priv Activation & ReLU \\
PointNet Hidden Units & [256, 128] \\
PointNet Activation & ELU \\
Policy Hidden Units & [512, 512, 256, 128] \\
Policy Activation & ELU \\
Learning Rate & $5\times10^{-3}$ \\
Num Envs & 8192 \\
Rollout Steps & 8 \\
Minibatch Size & 32768 \\
Num Mini Epochs & 5 \\
Discount & 0.99 \\
GAE $\tau$ & 0.95 \\
Advantage Clip $\epsilon$ & 0.2 \\
KL Threshold & 0.02 \\
Gradient Norm & 1.0 \\
Optimizer & Adam \\
Goal Update $d_{\rm tol}$ & 0.15 \\
\hline
\multicolumn{2}{c}{\textbf{Student}} \\
\hline
Vision PointNet Hidden Units & [64, 128] \\
Vision PointNet Activation & ReLU \\
Goal PointNet Hidden Units & [64, 128] \\
Goal PointNet Activation & ReLU \\
Transformer History Size & 30 \\
Transformer Num Heads & 2 \\
Transformer Depth & 2 \\
Transformer Embedded Dim & 128 \\
Multimodal Encoder Hidden Units & [128] \\
Multimodal Encoder Activation & ReLU \\
Multimodal Transformer Num Heads & 2 \\
Multimodal Transformer Depth & 2 \\
Latent Vector Dim $z$ & 128 \\
Decoder Hidden Unit & [256, 128] \\
Decoder Activation & ELU \\
Policy Hidden Units & [512, 512, 256, 128] \\
Policy Activation & ELU \\
Learning Rate & $1\times10^{-4}$ \\
Num Envs & 256 \\
Batch Size & 256 \\
Num Mini Epochs & 1 \\
Optimizer & Adam \\
Goal Update $d_{\rm tol}$ & 0.25 \\
\hline \hline
\end{tabular}}
\vspace{0.5em}
\caption{Policy training parameters and network architectures.}
\label{table:policy_param}
\vspace{-2em}
\end{table}

\section{Object Pose Tracking and Recovery}
\label{sec:appendix_pose_tracking}
We combine FoundationPose tracking with mask-guided re-registration to accommodate intermittent visual observations during in-hand manipulation. Algorithm~\ref{alg:pose_tracking_recovery} uses object-specific empirical upper score thresholds $\tau_{\mathrm{track}}(o)$ and $\tau_{\mathrm{recover}}(o)$ during tracking and recovery, respectively. An estimate is rejected when its score exceeds the threshold for the current mode. These rejection criteria are distinct in purpose from highest-score hypothesis selection within a recovery attempt and are not calibrated confidence bounds.

The pseudocode abstracts perception into three operations. \textsc{InitializePose} registers the initial pose and initializes the mask tracker. \textsc{TrackAndScore} refines the current candidate using the RGB-D frame and returns its score. \textsc{RecoveryCandidates} uses SAM2 mask tracking to generate pose hypotheses around the internal reference $L$'s viewing direction, estimates translation from masked depth, and refines and scores the hypotheses using FoundationPose. It returns an empty set if the mask score does not exceed $0.9$ or sufficient masked depth is unavailable.

\begin{algorithm}[t]
\caption{Object-specific pose rejection and recovery}
\label{alg:pose_tracking_recovery}
\footnotesize
\begin{algorithmic}[1]
\REQUIRE RGB-D frames $F_t$, thresholds $\tau_{\mathrm{track}}(o)$ and $\tau_{\mathrm{recover}}(o)$
\STATE $P\leftarrow\textsc{InitializePose}()$; $L\leftarrow P$; $m\leftarrow\mathrm{RECOVER}$
\FOR{each frame $F_t$}
    \STATE $(P,s)\leftarrow\textsc{TrackAndScore}(F_t,P)$
    \IF{$s\leq\tau_m(o)$}
        \STATE $L\leftarrow P$
        \STATE Publish $(P,\mathrm{valid}=\mathrm{true})$
        \STATE $m\leftarrow\mathrm{TRACK}$
    \ELSE
        \STATE Publish $(\mathrm{valid}=\mathrm{false})$
        \STATE $m\leftarrow\mathrm{RECOVER}$
        \STATE $(H,r)\leftarrow\textsc{RecoveryCandidates}(F_t,L)$
        \IF{$H\neq\emptyset$}
            \STATE $j\leftarrow\arg\max_i r_i$; $P\leftarrow H_j$
            \IF{$r_j\leq\tau_{\mathrm{recover}}(o)$}
                \STATE $L\leftarrow P$
            \ENDIF
        \ENDIF
    \ENDIF
\ENDFOR
\end{algorithmic}
\end{algorithm}

Here, $P$ is the current candidate, $L$ is the internal accepted reference, and $m$ selects the tracking or recovery threshold. The object model, camera intrinsics, and initial mask are fixed inputs to the abstracted perception operations. Recovery updates the candidate and, conditionally, the reference; it does not publish a valid observation. A recovered pose becomes valid only after a subsequent tracking update passes the recovery threshold.

At each policy step, a newly accepted pose refreshes the stored pose observation and resets its age. During tracking loss, the last accepted observation is retained, its availability flag is set to false, and its age increases with elapsed time. The policy continues manipulation using this observation history together with tactile, proprioceptive, and point-cloud inputs.

\section{Simulated Objects}
\begin{figure}[h]
    \centering
    \includegraphics[width=1\linewidth]{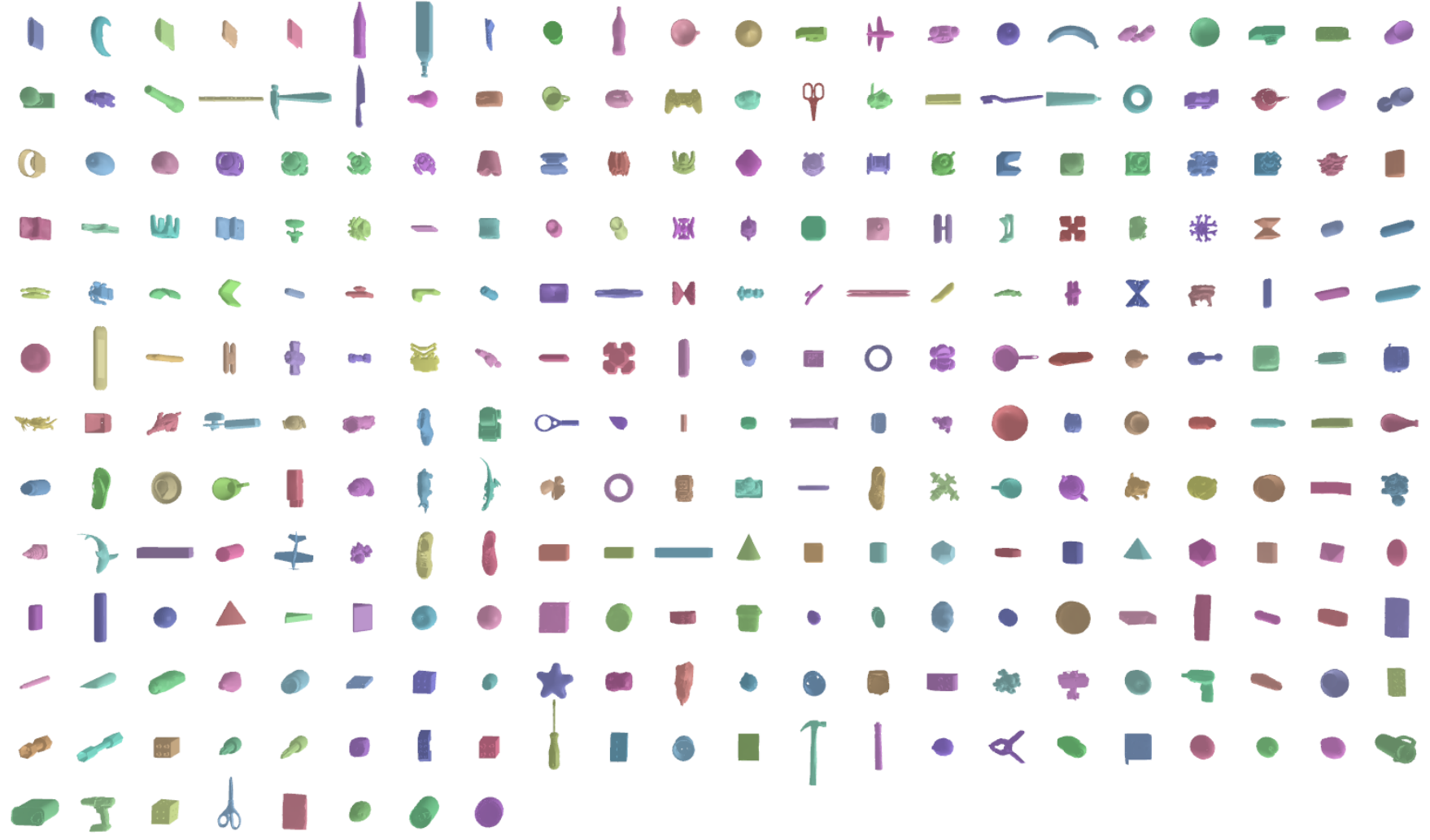}
    \vspace{-1.8em}
    \caption{DexViTac object sets containing 272 diverse objects.}
    \label{fig:full_sim_objects}
\end{figure}

We curate a dataset of 272 objects, comprising 227 training objects and 45 test objects. The objects are sourced from multiple datasets, including YCB~\cite{calli2017ycb}, ContactDB~\cite{brahmbhatt2019contactdb}, Google Scanned Objects~\cite{downs2022google}, Blender assets, and a set of primitive shapes. To ensure feasibility for in-hand reorientation with fingertip precision grasps, some objects are uniformly rescaled to fit within the hand workspace while preserving their aspect ratios. The dataset consists of rigid objects with diverse geometric properties, without restriction to specific object categories. The full object set is illustrated in Fig.~\ref{fig:full_sim_objects}.

\section{Hardware Design}
\label{sec:hardware_design}
\begin{figure}[h]
    \centering
    \includegraphics[width=1\linewidth]{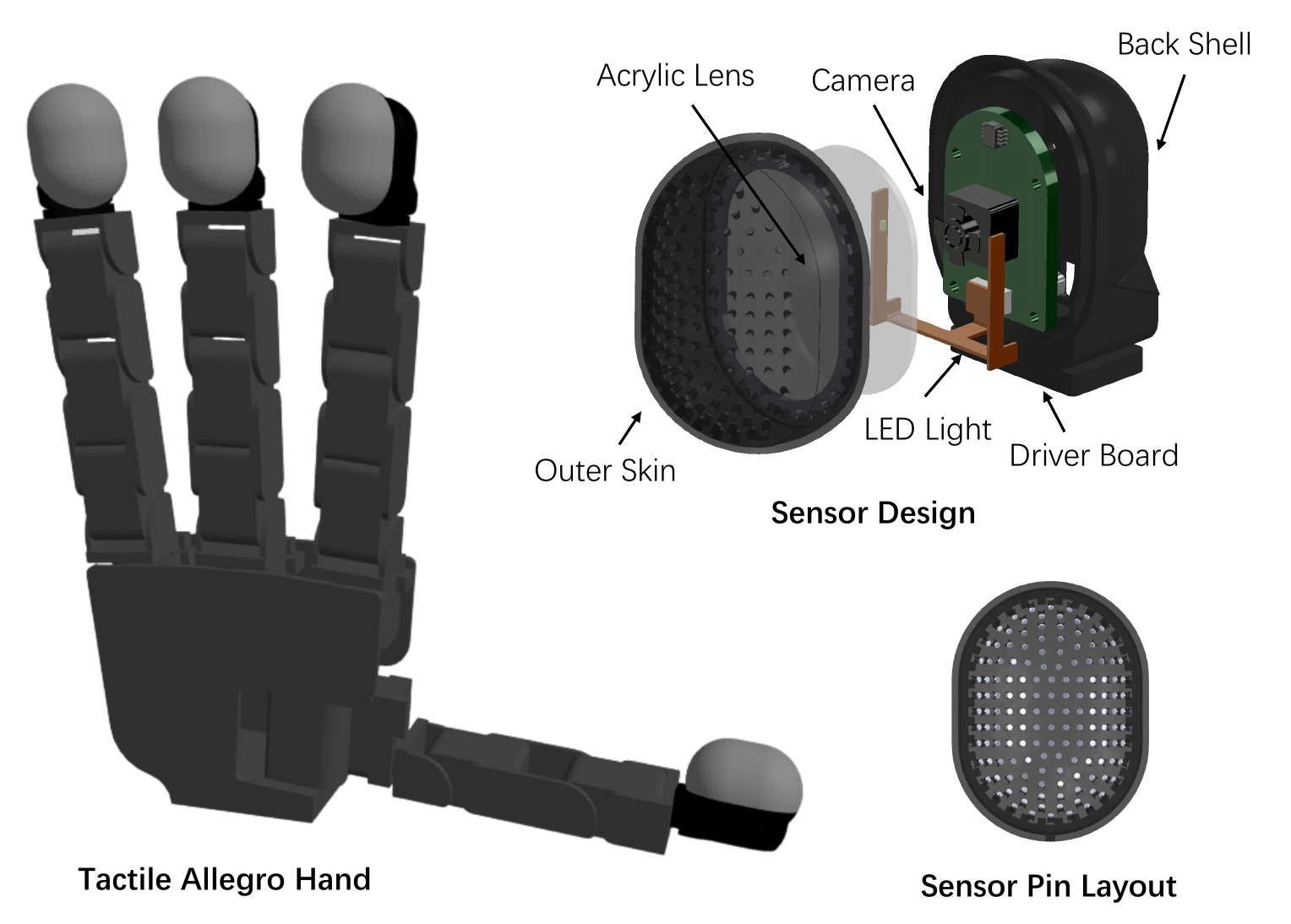}
    \vspace{-1.8em}
    \caption{Tactile Allegro hand design, attached with custom vision-based tactile sensors.}
    \label{fig:allegro_hardware}
\end{figure}

We use a modified version of the DigiTac sensor~\cite{lepora2022digitac} to provide tactile sensing. The sensor is a front-facing, fingertip-style design with a soft elastomer-filled skin that serves as the contact sensing surface. Compared to design of the previous work~\cite{pmlr-v270-yang25c}, the sensor has an improved outer casing and skin design that provides a smoother contact surface and enhances fingertip dexterity. This enables more reliable manipulation of a wider range of object geometries. We orient the sensors relative to the fingers with offsets (thumb, index, middle, ring) of ($-20^\circ$, $-30^\circ$, $0^\circ$, $45^\circ$), respectively, to better reflect natural fingertip tactile sensing. An illustration of the hardware integration is shown in Figure~\ref{fig:allegro_hardware}.

\end{document}